\PassOptionsToPackage{table}{xcolor}
\documentclass[10pt,twocolumn,letterpaper]{article}
\usepackage[pagenumbers]{cvpr}
\usepackage{amsmath,amssymb}
\usepackage{booktabs}
\usepackage{graphicx}
\usepackage{xspace}
\newcommand{\silence}{\textsc{Silence}\xspace}
\newcommand{\hold}{\textsc{Standby}\xspace}
\newcommand{\respond}{\textsc{Response}\xspace}
\newcommand{\method}{BLIP-Live-Jev\xspace}

\newcommand{\inc}[1]{\ensuremath{_{\text{\textcolor{PineGreen}{(+#1)}}}}}
\newcommand{\dec}[1]{\ensuremath{_{\text{\textcolor{RedOrange}{(-#1)}}}}}
\newcommand{\withdelta}[2]{%
  \begingroup
  \renewcommand{\arraystretch}{0}%
  \begin{tabular}[c]{@{}c@{}}#1\\[0.85ex]#2\end{tabular}%
  \endgroup
}
\definecolor{techgray}{RGB}{240,240,240}
\definecolor{whenblue}{RGB}{229,240,250}

\definecolor{cvprblue}{rgb}{0.21,0.49,0.74}
\usepackage[pagebackref,breaklinks,colorlinks,allcolors=cvprblue]{hyperref}
\usepackage{multirow}
\def\confName{CVPR}
\def\confYear{2027}
\title{BLIP-Live-Jev: Learning Jev-Style Response Decision Controller\\for Proactive Streaming Video Assistance}
\author{%
Kanchana Ranasinghe\qquad Artemis Panagopoulou\qquad Wenting Zhao\\
Shelby Heinecke\qquad Huan Wang\qquad Silvio Savarese\qquad Honglu Zhou\\[0.35em]
Salesforce AI Research \vspace{0.5em} \\
\texttt{\href{https://bliplive.salesforceresearch.ai}{bliplive.salesforceresearch.ai}} \\}
\AddToShipoutPicture*{%
  \AtTextUpperLeft{%
    \put(\LenToUnit{\textwidth},\LenToUnit{7pt}){%
      \makebox(0,0)[rb]{\includegraphics[width=0.7in]{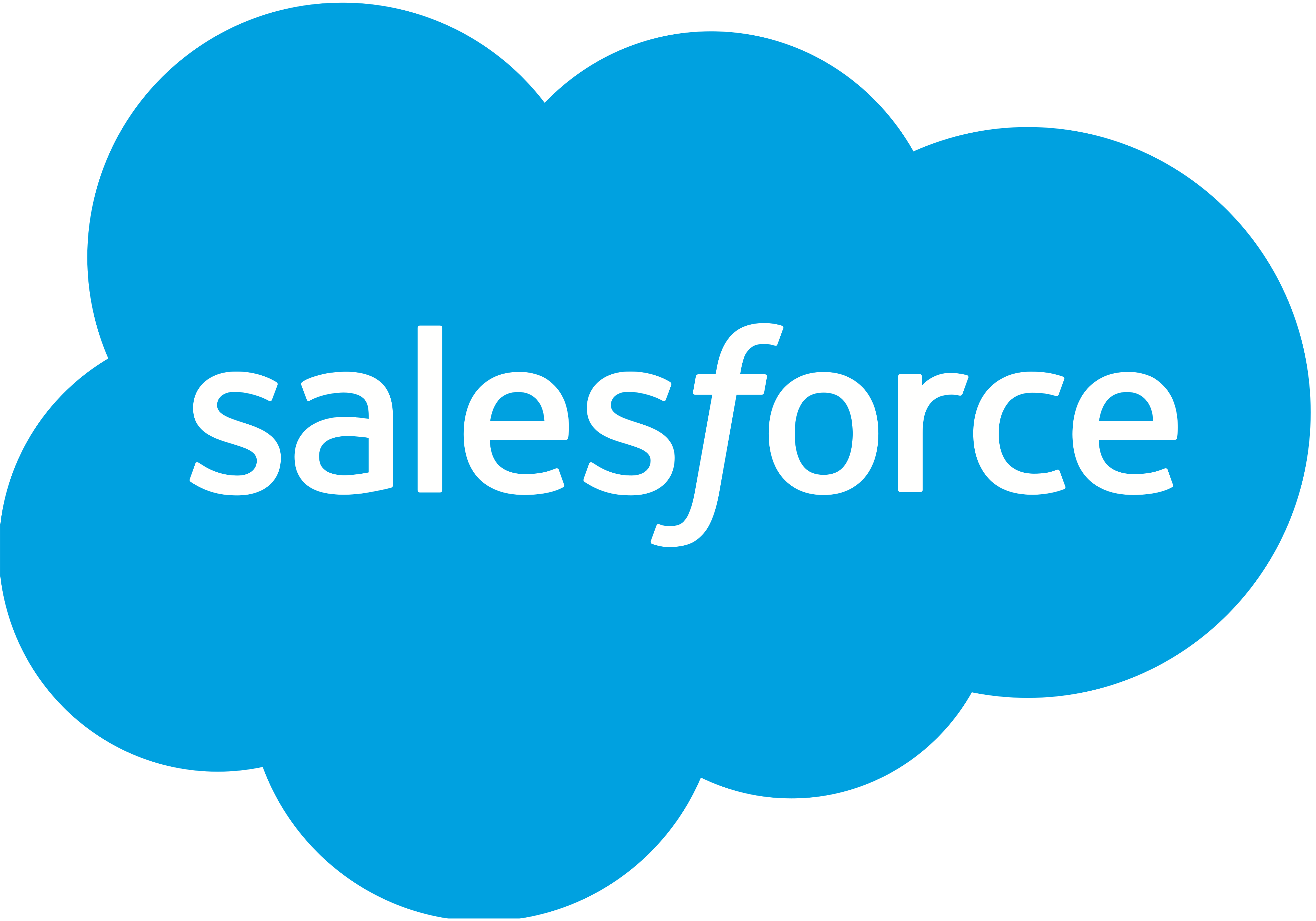}}%
    }%
  }%
}
\hypersetup{%
  pdftitle={BLIP-Live-Jev: Learning Jev-Style Response Decision Controller for Proactive Streaming Video Assistance},
  pdfauthor={Kanchana Ranasinghe, Artemis Panagopoulou, Wenting Zhao, Shelby Heinecke, Huan Wang, Silvio Savarese, Honglu Zhou}%
}

\begin{document}
\maketitle

\begin{abstract}

Proactive streaming video assistants must repeatedly decide when to speak, while avoiding premature, repetitive, or incorrect statements. 
Continuous monitoring is essential, but useful responses are sparse. 
We present \method, a framework that separates a dedicated Jev-style response controller from a response generation model.
Formulating response decisions as an LLM-based classification task combines the strengths of pretrained VLMs with the inference efficiency gained by avoiding iterative generation. We first construct a training pipeline with supervised tuning followed by RL tuning, leveraging this inference efficiency to perform whole-episode rollouts on videos up to 300 seconds long. This trains response control over complete interactions without updating the answer model. 
We evaluate our resulting controller model on 14 tasks across three benchmarks, achieving a strong balance between inference cost and performance. Results show improved interaction quality on long egocentric videos including state-of-the-art performance on ESTP-Bench, up to 9x faster amortized inference when integrated with a Qwen3.5 model, and up to 96\% lower token usage when integrated with Gemini and OpenAI APIs. 
Our code and models are released publicly.
\end{abstract}

\begin{figure}[t]
\centering
\includegraphics[width=\columnwidth]{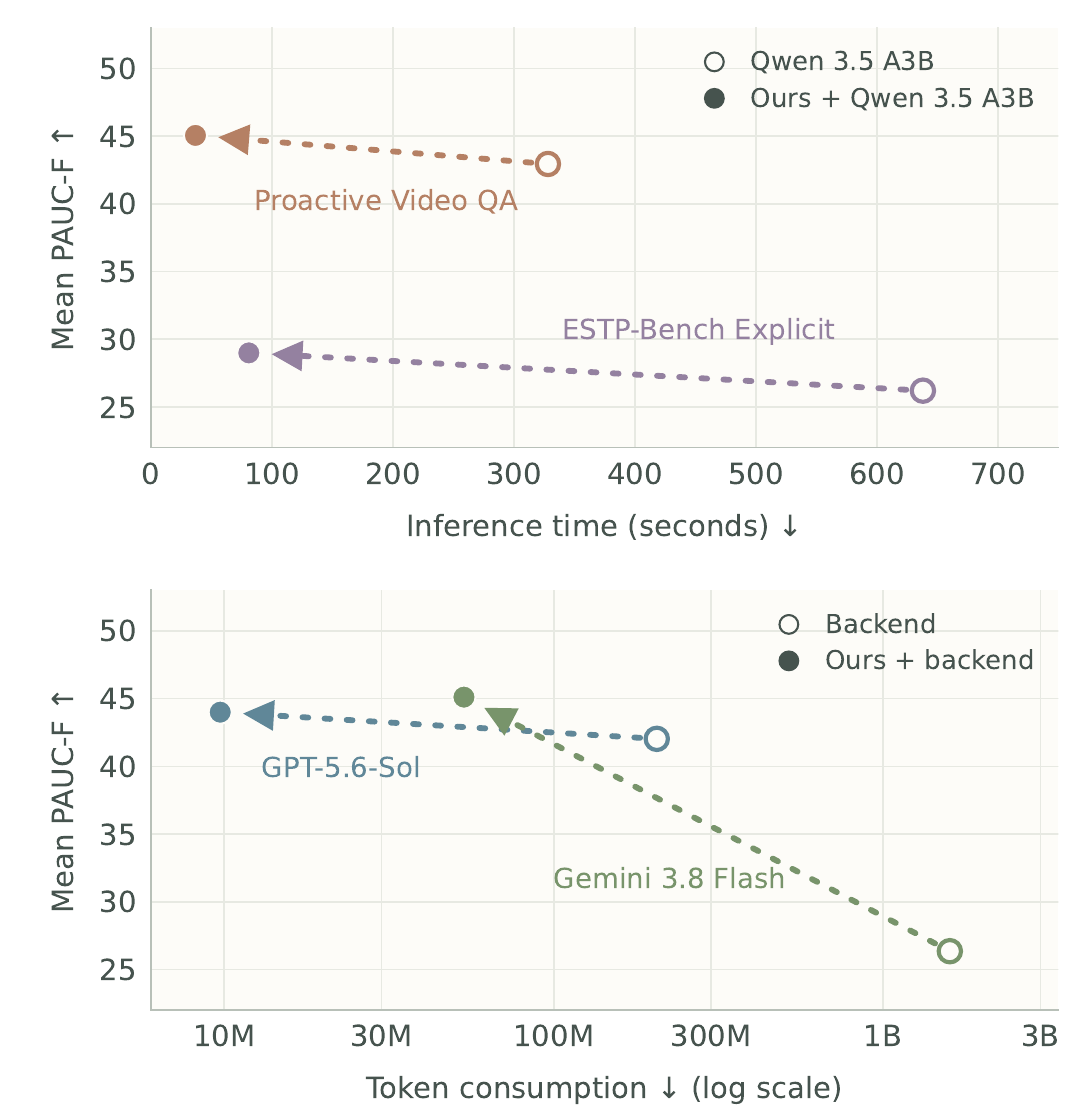}
\vspace{-1.5em}
\caption{\textbf{Inference Efficiency of \method.} 
(Above) Mean PAUC-F increases with inference speedup of 9.0x on ProactiveVideoQA \cite{wang2025proactivevqa} and 7.9x on ESTP-Bench (Explicit Proactive Split), when integrating our \method with a Qwen3.5-A3B model. 
(Below) Mean PAUC-F on ProactiveVideoQA \cite{wang2025proactivevqa} increases while using 95.3\% fewer tokens with \texttt{GPT-5.6-Sol} and 96.6\% fewer tokens with \texttt{Gemini-3.8-Flash} by integrating \method.}
\label{fig:web_efficiency}
\vspace{-1.0em}
\end{figure}

\begin{figure*}[t]
\centering
\includegraphics[width=0.94\textwidth]{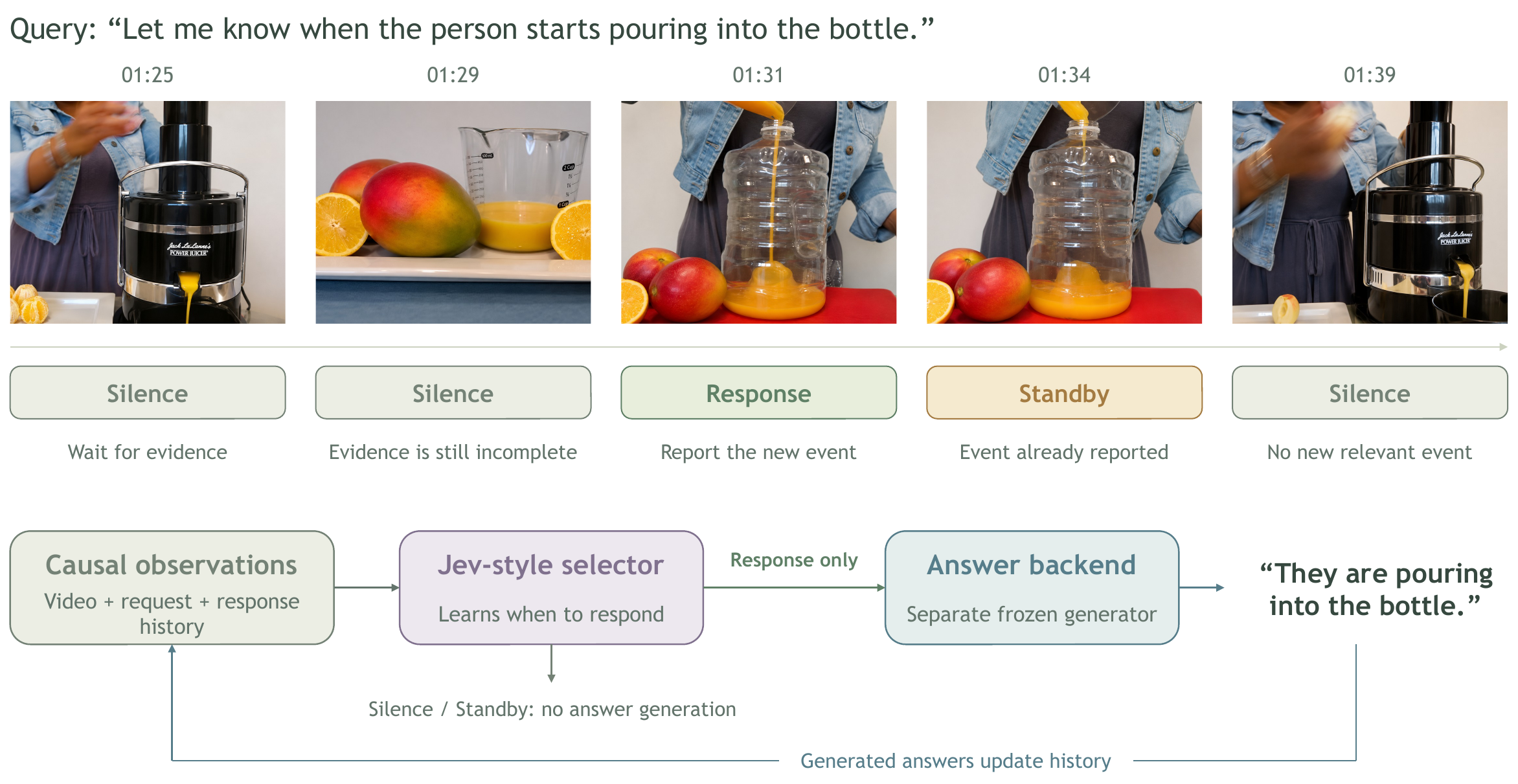}
\vspace{-0.5em}
\caption{\textbf{Learning when to speak independently of answer generation.} A standing request remains active as video evidence arrives. Our Jev-style selector waits while the requested event is absent, invokes a separate answer backend when new evidence warrants a response, and selects \hold\ while the reported event continues. Actual generated answers enter later interaction history.}
\vspace{-0.5em}
\label{fig:teaser}
\end{figure*}

\section{Introduction}

Proactive video assistance requires continuous monitoring but only occasional, well-timed responses.
Invoking a large answer model at every observation is therefore costly. 
A smaller controller could decide when to call it, but this decision still requires understanding the video, the user request, and what has already been reported. Making these timing decisions efficient while leveraging the knowledge available in pretrained vision-language models (VLMs) remains a central challenge.

Earlier work explores response timing prediction separated from autoregressive textual response generation in VLMs. 
VideoLLM-online uses a streaming EOS token prediction objective to learn when to respond~\cite{chen2024videollmonline}, while StreamBridge uses a compact external activation model with a binary classification head~\cite{wang2025streambridge}. Similarly, Dispider separates perception and response decision-making from asynchronous answer generation~\cite{qian2025dispider}. Such modular approaches motivate separating continuous monitoring from answer generation.

However, recent methods that achieve state-of-the-art performance on proactive streaming tasks unify response timing and answer generation. VideoChat3 and BLIP-Live use supervised fine-tuning to train models to predict explicit response-state tokens followed by answer text~\cite{li2026videochat3,pace}, while MMDuet2 similarly learns to interleave response-state prediction and answer generation through multi-turn reinforcement learning~\cite{wang2026mmduet2}. In these later formulations, response-state decisions and answer text are generated through the same interface.

Motivated by the recent success of Jev-style structured decision models across diverse visual tasks~\cite{jevany}, we investigate whether such efficient controllers built on pretrained multimodal representations can support response-state decisions in proactive streaming assistance.
Recent methods such as Visual-Jev and PixelJev read candidate probabilities from pretrained vision-language models for image-based decisions~\cite{yu2026visualjev,zhou2026pixeljev}; VideoJev scores temporal intervals and answer options for video grounding and question answering~\cite{zhu2026videojev}. RoboJev predicts task success from robot videos~\cite{chen2026robojev}, while JevVLA learns an energy function to select and refine robot actions~\cite{wang2026jevvla}. These methods use different readouts, but share an emphasis on explicit decisions rather than open-ended answer text. We build on this direction using a JevAny-style contextual action selector~\cite{jevany} for response control in proactive streaming tasks.

We present \method, a framework for learning a dedicated Jev-style response controller for proactive streaming video assistance (Fig.~\ref{fig:teaser}). 
We construct a suitable training pipeline consisting of supervised fine-tuning followed by whole-episode reinforcement learning, leveraging the model's inference efficiency to train on rollouts up to 300 seconds long.
Compared with binary activation heads, our controller scores contextual descriptions of three response actions directly. 
During whole-episode training, the controller retains its own decisions and the actual generated answers in its interaction history, learning from their combined effects on interaction quality. 
Unlike generative response policies, our method updates only the response controller while keeping answer-generation weights fixed. 
We further demonstrate that the same controller, trained with a single Qwen3.5 answer backend, transfers to closed-source GPT and Gemini API models without additional controller training. Together, these results support three contributions:
\begin{enumerate}
\item \textbf{Learning dedicated response control:} We develop a Jev-style controller for proactive streaming video assistance along with a suitable supervised fine-tuning and whole-episode reinforcement learning pipeline.
\item \textbf{Transfer across answer models:} We show that a controller trained with a single Qwen3.5 answer backend transfers to \texttt{GPT-5.6-Sol} and \texttt{Gemini-3.8-Flash} API models without additional controller training or backend-specific tuning.
\item \textbf{Efficient proactive assistance.} We demonstrate up to 9x speedup in local inference time and up to 96\% reduction in commercial-model API token consumption while preserving competitive interaction quality (\Cref{fig:web_efficiency}).
\end{enumerate}

\section{Related Work}

\paragraph{Proactive streaming video and evaluation.} Response timing is an integral aspect of proactive streaming video assistants. Benchmarks such as ProactiveVideoQA and ESTP-Bench reveal that models struggle to respond promptly while avoiding unnecessary outputs~\cite{wang2025proactivevqa,zhang2025eyeswideopenego}. BLIP-Live explicitly assesses this trade-off using PAUC-F, which combines PAUC's quality--timeliness score with an explicit firing-precision term~\cite{pace}. Several methods control response timing through the answering VLM, using auxiliary classifiers~\cite{wang2024mmduet} or supervised EOS and response-state predictions~\cite{chen2024videollmonline,li2026videochat3,pace}. We instead learn a dedicated response selector that determines when to invoke a separate frozen answer model.

\paragraph{Separating decisions from generation.} Earlier work has also explored external mechanisms for controlling response generation. Such methods are categorized into training-free and learning-based approaches. Training-free methods control responses by tracking query and answer context~\cite{chatterjee2026dontpause} or suppressing repetitive generated responses via a rule-based harness~\cite{wang2026provmem}. Learning-based methods such as StreamBridge and Dispider use supervised response-timing labels to train separate binary classifiers that decide when to respond~\cite{wang2025streambridge,qian2025dispider}. Em-Garde takes a different approach by training a model to propose relevant visual cues using downstream triggering rewards. These cues are then matched against incoming video using a frozen embedding model and a threshold-based triggering rule~\cite{zheng2026emgarde}. Our method uses a Jev-style contextual selector~\cite{jevany} that directly scores response actions from the video, user query, and interaction history, including actual earlier answers. A separate frozen answer model is invoked only when the selector
chooses to respond.

\paragraph{Learning proactive interaction.} Training on supervised timing labels under annotated histories can leave a mismatch with deployment, where earlier model outputs influence subsequent response decisions~\cite{li2026streampro,tian2026syncpro}. To address this and related challenges, earlier work leverages reinforcement learning to improve proactive response behavior. MMDuet2 and StreamPro apply GRPO to jointly optimize response generation and timing within a single generative policy~\cite{wang2026mmduet2,li2026streampro}. SyncPro optimizes distinct reasoning and response adapters on a shared backbone through complete causal rollouts and timing-based trajectory rewards~\cite{tian2026syncpro}. TurnWise addresses credit assignment across turns and balances the contributions of waiting and response decisions to the training objective~\cite{dong2026turnwise}. Unlike these approaches, we use RL to optimize only the response selector while keeping the answer model frozen. Unlike MMDuet2's short training spans with ground-truth preceding replies~\cite{wang2026mmduet2}, our complete causal rollouts retain the selector's own decisions and actual generated answers throughout
each episode. We use RLOO~\cite{ahmadian2024rloo} with PAUC-F--aligned episode rewards to learn response control from its effects on answer quality, timeliness, and firing precision.

\section{Proactive Response Decisions}
\label{sec:formulation}
\paragraph{Causal streaming interaction.}
Let $q$ be a standing user request and $V_t$ the video evidence available at timestamp $t$. The selector observes three inputs,
\begin{equation}
 x_t=(q,V_t,M_t),
\end{equation}
where $V_t$ contains recent frames up to $t$, and $M_t$ is the interaction history. This history is the selector's memory: it contains earlier actions and answers, including any eligible earlier responses outside the visual window. Future frames, future actions, and reference answers are unavailable. A policy $\pi_\theta$ selects $a_t$ from
\begin{equation}
 \mathcal A=\{\silence,\hold,\respond\}.
\end{equation}
\silence\ indicates that no relevant response is warranted. \hold\ indicates that there is evidence that an already reported event is continuing, so another answer would be redundant. \respond\ indicates sufficient new evidence to answer the request. We retain these semantics from BLIP-Live~\cite{pace}.

\paragraph{Separate answer backend.}
Only \respond\ invokes a generator $G_\phi$, which receives $q$, $V_t$, and $M_t$ and produces an answer $y_t$. 
The resulting turn updates the interaction history used at later timestamps:
\begin{equation}
 M_{t+1}=U(M_t,a_t,y_t),
 \label{eq:history}
\end{equation}
with an empty answer $y_t$ for non-response actions ($U$ is a combination operator). 
During training, we keep the generator parameters $\phi$ fixed and  update only the selector parameters $\theta$. 
Both non-response actions suppress answer generation (i.e. equivalent to silence), but their action records in the updated history distinguish irrelevant evidence from a continuing event already covered.

This is a sequential policy rather than independent frame classification. An emitted answer can establish that an event has been covered, while an incorrect or incomplete answer can change the context of later decisions. Parameter separation permits backend replacement; it does not imply identical response schedules after replacement.

\paragraph{Interaction quality.}
We use PAUC-F~\cite{pace}, which combines PAUC's quality-weighted timeliness component $R$ with useful-fire precision $P$:
\begin{equation}
 P=\frac{N_{\mathrm{useful}}}{N_{\mathrm{fires}}},\qquad
 F=\frac{2PR}{P+R}.
 \label{eq:paucf}
\end{equation}
Here $N_{\mathrm{fires}}$ counts every emitted answer. Each target turn contributes at most one useful response, using its earliest positively judged in-window answer; additional responses increase the denominator. 
$R$ is the official PAUC component, not ordinary event recall.
$P=0$ when $N_{\mathrm{fires}}=0$ and $F=0$ when $P+R=0$.

\section{Learning a Jev Response Selector}
\label{sec:method}
\begin{figure*}[t]
\centering
\includegraphics[width=\textwidth]{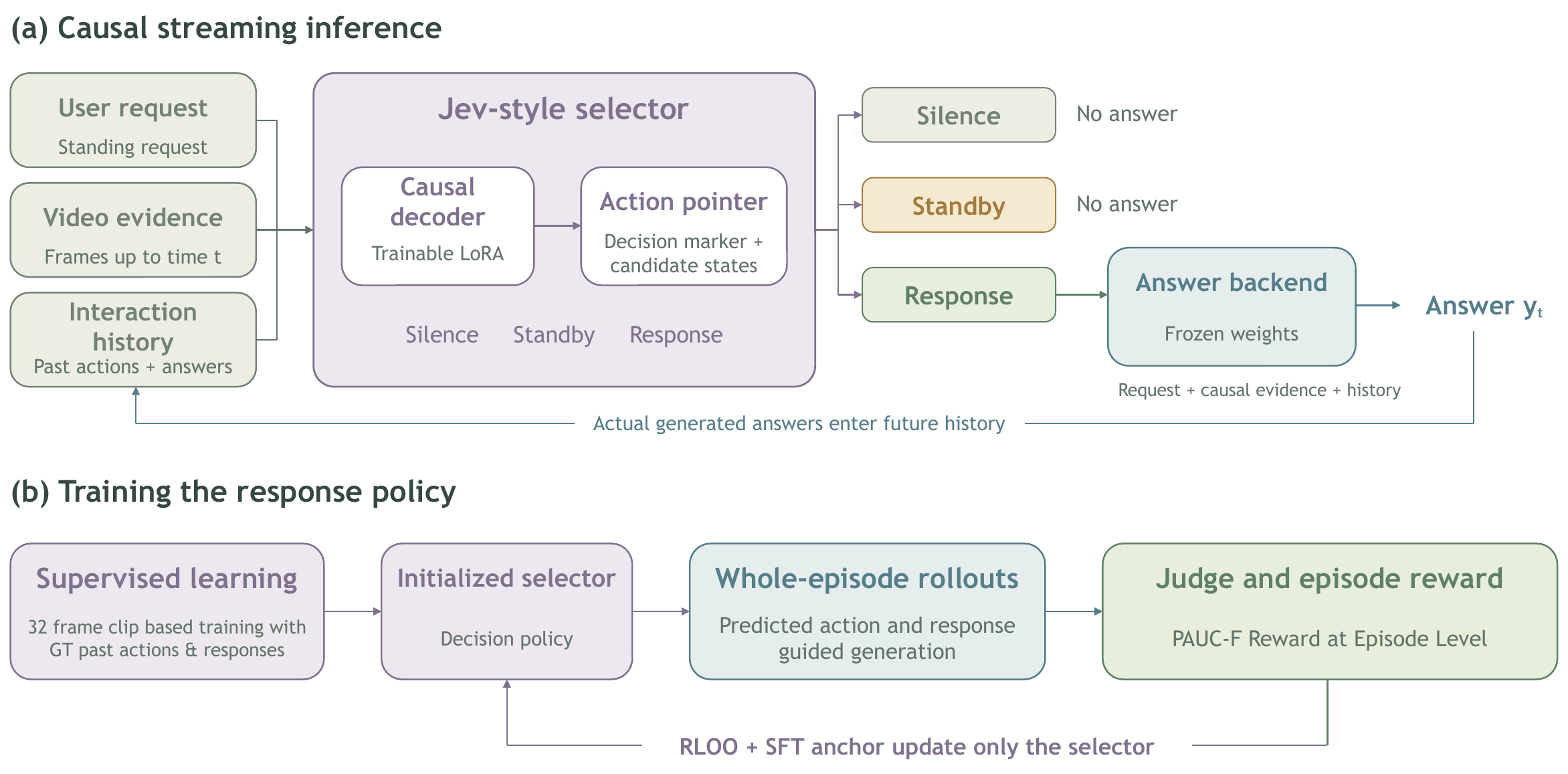}
\caption{\textbf{\method Formulation and Training.} 
(a) At each timestamp, a Jev-style selector scores three actions from the user request $q$, video evidence $V_t$, and interaction history $M_t$. Only \respond\ invokes the frozen answer backend. (b) Supervised learning uses 32-frame clips with ground-truth prior actions and responses. RL instead collects complete episodes using sampled actions and actual generated answers. An episode-level PAUC-F reward supplies RLOO advantages; a supervised anchor and training-only regularization stabilize selector updates. Generator and judge weights remain frozen. We use GPT-4.1 judging for the RL tuning stage.}
\label{fig:method}
\end{figure*}

Our framework contains a Jev-style selector and a separate answer backend. We first learn the selector from annotated streaming histories, then refine its behavior through whole-episode interaction. Figure~\ref{fig:method} summarizes both stages. Base and visual-encoder weights remain frozen; training updates the selector's decoder adapters and action pointer.

\subsection{Contextual Action Selection}
\paragraph{Decision representation.}
We append descriptions of the three actions and a final decision marker to the causal observation $x_t$. The shared decoder computes a contextual state $u_{t,a}$ at the end of each action description and a marker state $h_t^\star$. Following the JevAny pointer readout~\cite{jevany}, learned projections compare the marker with each candidate:
\begin{equation}
 \ell_{t,a}=\frac{(W_qh_t^\star)^\top(W_ku_{t,a})}{\sqrt d},
 \quad \pi_\theta(a\mid x_t)=\operatorname{softmax}_a(\ell_t).
 \label{eq:pointer}
\end{equation}
Candidate states depend on the causal context. The pointer scores the three actions within one decoder pass, without action-string decoding.

\paragraph{Deployment.}
During evaluation, we select
\begin{equation}
 a_t=\arg\max_{a\in\mathcal A}\ell_{t,a}.
 \label{eq:argmax}
\end{equation}
The learned scores are unmodified: we add no action offsets, response thresholds, calibration, or cooldowns. The generator is called only when $a_t=\respond$, and its actual output is written into the interaction history at later timestamps. 

\subsection{Supervised Initialization}
\paragraph{Streaming clips and targets.}
We use the BLIP-Live-780K dataset, $\mathcal D$, for response content and temporal intervals~\cite{pace}. We construct 32-frame causal clips with inputs $q$, $V_t$, and $M_t$. The interaction history contains timestamps, earlier actions, preceding ground-truth answers, and coverage outside the clip. Irrelevant positions receive \silence, newly actionable evidence receives \respond, and eligible continuations after a reported event receive \hold. Trailing and post-response negatives teach that a standing request does not require continuous output.

\paragraph{Action supervision.}
Given annotated observations $x_t^*$ and actions $a_t^*$, we minimize
\begin{equation}
 \mathcal L_{\mathrm{SFT}}=-\mathbb E_{(x_t^*,a_t^*)\sim\mathcal D}
 \log\pi_\theta(a_t^*\mid x_t^*).
 \label{eq:sft}
\end{equation}
Answer text supplies prior context but receives no answer-generation loss in this stage. SFT establishes action semantics; RL then trains on the policy's own response sequences.

\subsection{Whole-Episode Reinforcement Learning}
\paragraph{On-policy interaction.}
Starting from the supervised selector, we sample $K$ complete trajectories for an episode. At each timestamp, an action is sampled from $\pi_\theta(\cdot\mid x_t)$. A response calls the frozen generator, and subsequent observations carry that trajectory's own actions and answers in $M_t$. Later decisions are affected by earlier actions and generated answers. 
Rollouts reach up to 300 seconds on our RL tuning videos. 
Episode lengths vary, but each decision uses a bounded causal window of at most 32 recent frames.

\paragraph{Episode reward.}
For episodes with target responses, the emitted sequence receives the GPT-4.1 judged episode PAUC-F. We define $F(\tau)\in[0,1]$ as that reported episode score divided by 100:
\begin{equation}
 r(\tau)=
 \begin{cases}
 F(\tau), & \text{at least one target response},\\
 -0.25N_{\mathrm{fires}}(\tau), & \text{no target response}.
 \end{cases}
 \label{eq:reward}
\end{equation}
We use $\omega=0.5$ and preserve native reply windows and absolute timestamps. All sampled fires count, including redundant or out-of-window responses. The frozen judge scores generated answer content against references; arriving within a target window is insufficient for semantic credit. Reference answers are available to the scorer, never to the acting policy. The event-free branch penalizes interruptions without assigning a positive reward for waiting.

\paragraph{Trajectory-relative learning.}
We use REINFORCE with a leave-one-out baseline (RLOO)~\cite{ahmadian2024rloo}. For the $K$ trajectories of one episode, the detached advantage is
\begin{equation}
 A_{e,k}=r(\tau_{e,k})-\frac{1}{K-1}\sum_{j\ne k}r(\tau_{e,j}).
 \label{eq:rloo}
\end{equation}
The policy loss sums the selected action log-probabilities over every episode and trajectory in the batch:
\begin{equation}
 \mathcal L_{\mathrm{PG}}=-\frac{1}{C}
 \sum_{e=1}^{E}\sum_{k=1}^{K} w_{e} A_{e,k}
 \sum_{t=1}^{T_{e,k}}
 \log\pi_\theta(a_{e,k,t}\mid x_{e,k,t}).
 \label{eq:policy}
\end{equation}
Here $E=8$ and $K=4$, so the outer sum covers all 32 trajectories. Each source weight is $w_e=0.25$, and $C=32\times 32=1024$. We do not divide each trajectory by its own length. The same episode advantage weights response and non-response decisions. We use no learned critic and no group-standard-deviation normalization; equal-reward groups have zero reward-based policy gradient.

\paragraph{Retaining supervised behavior.}
We include a categorical KL penalty relative to the frozen supervised reference policy $\pi_0$, an entropy bonus, and a supervised anchor:
\begin{align}
 \mathcal L_{\mathrm{RL}}={}&\mathcal L_{\mathrm{PG}}
 +\beta\,\overline{D_{\mathrm{KL}}(\pi_\theta\Vert\pi_0)}
 -\eta\,\overline{\mathcal H(\pi_\theta)}\nonumber\\
 &+\lambda\mathcal L_{\mathrm{anchor}}.
 \label{eq:total}
\end{align}
The bars denote weighted sums over collected decisions with the same normalization as Eq.~\ref{eq:policy}. The anchor is action cross-entropy on supervised examples. No gradient passes through the judge, sampled history, reward calculation, or answer generator. We describe this objective as PAUC-F--aligned: episode PAUC-F is its task reward, but the total loss also contains regularization, and mean episode $F$ differs from benchmark-global $F$.

\begin{table*}[t]
\centering
\caption{\textbf{Results on ProactiveVideoQA.} 
We report PAUC-F \cite{pace} with GPT-4.1 judgments. 
Baseline values are from \cite{pace}; bold and underline mark the best and second-best scores. Mean is average of the four subsets. 
Our methods and directly comparable baselines are highlighted. 
We evaluate our \method framework using 3 different MLLMs for answer generation. 
Note that our model was directly integrated with GPT and Gemini (bottom two rows) with no additional tuning to align with the different generation models. 
For When2Speak + MLLM, parentheses report performance differences from the corresponding MLLM baseline: \textcolor[RGB]{16,136,110}{(+)} gains and \textcolor[RGB]{241,75,46}{($-$)} losses.
}
\label{tab:proactive_videoqa}
\small
\renewcommand{\arraystretch}{1.18}
\setlength{\tabcolsep}{6pt}
\resizebox{\textwidth}{!}{%
\begin{tabular}{l|ccc|ccc|ccc|ccc|ccc}
    \toprule
    Model & \multicolumn{3}{c|}{\texttt{[WEB]}} & \multicolumn{3}{c|}{\texttt{[EGO]}} & \multicolumn{3}{c|}{\texttt{[TV]}} & \multicolumn{3}{c|}{\texttt{[VAD]}} & \multicolumn{3}{c}{\texttt{[Mean]}} \\
    \hline
    $\omega=$ & 0.0 & 0.5 & 1.0 & 0.0 & 0.5 & 1.0 & 0.0 & 0.5 & 1.0 & 0.0 & 0.5 & 1.0 & 0.0 & 0.5 & 1.0 \\
    \hline
    \hline
    \multicolumn{16}{l}{\textit{Proprietary Models}} \\
    \hline
    GPT-4.1~\cite{openai2025gpt41} & \textbf{57.92} & \underline{60.19} & 62.31 & 33.15 & 34.33 & 35.36 & 31.30 & 32.56 & 33.58 & 28.00 & 28.80 & 29.49 & 37.59 & 38.97 & 40.19 \\
    GPT-4.1-mini~\cite{openai2025gpt41} & 54.36 & 57.19 & 59.81 & 21.63 & 22.07 & 22.44 & 24.07 & 24.82 & 25.42 & 19.92 & 20.36 & 20.74 & 30.00 & 31.11 & 32.10 \\
    Gemini-2.5-Pro~\cite{geminiteam2025gemini25} & 55.13 & 57.67 & 60.01 & 32.70 & 33.97 & 35.06 & 36.14 & 37.98 & 39.48 & 23.84 & 24.53 & 25.11 & 36.95 & 38.54 & 39.92 \\
    Gemini-2.5-Flash~\cite{geminiteam2025gemini25} & 40.02 & 41.31 & 42.45 & 9.27 & 9.33 & 9.38 & 17.92 & 18.33 & 18.65 & 4.31 & 4.33 & 4.35 & 17.88 & 18.33 & 18.71 \\
    Gemini-3.1-Pro~\cite{geminiteam2026gemini31pro} & 50.21 & 52.76 & 55.00 & 19.83 & 20.13 & 20.38 & 37.62 & 39.49 & 41.02 & 0.66 & 0.66 & 0.66 & 27.08 & 28.26 & 29.27 \\
    Gemini-3.5-Flash-Lite~\cite{geminiteam2026gemini35flashlite} & 48.78 & 51.20 & 53.33 & 11.14 & 11.23 & 11.31 & 20.44 & 20.96 & 21.38 & 0.44 & 0.44 & 0.44 & 20.20 & 20.96 & 21.62 \\
    Gemini-Live-2.5~\cite{geminiteam2025gemini25} & 42.04 & 46.59 & 50.29 & 9.89 & 10.00 & 10.09 & 6.85 & 6.94 & 7.03 & 7.60 & 7.65 & 7.69 & 16.60 & 17.80 & 18.78 \\ \rowcolor{techgray}
    GPT-5.6-Sol~\cite{openai2026gpt56} & \underline{57.62} & \textbf{60.35} & \underline{62.87} & 31.01 & 32.03 & 32.92 & \underline{38.75} & \underline{40.94} & \underline{42.74} & 33.59 & 34.81 & 35.90 & 40.24 & 42.03 & 43.61 \\ \rowcolor{techgray}
    Gemini-3.8-Flash~\cite{geminiteam2026gemini38flash} & 51.22 & 53.84 & 56.15 & 19.12 & 19.44 & 19.71 & 30.56 & 31.78 & 32.76 & 0.33 & 0.33 & 0.33 & 25.31 & 26.35 & 27.24 \\

    \hline
    \multicolumn{16}{l}{\textit{Open-Weight Models (No Streaming Video Training)}} \\
    \hline
    Molmo2 8B~\cite{clark2026molmo2} & 36.17 & 38.22 & 40.07 & 10.70 & 10.81 & 10.90 & 9.79 & 9.88 & 9.95 & 6.61 & 6.64 & 6.66 & 15.82 & 16.39 & 16.90 \\
    MiniCPM-V 4.5~\cite{yu2026minicpmv} & 37.16 & 39.43 & 41.40 & 11.88 & 12.04 & 12.18 & 4.38 & 4.40 & 4.41 & 4.38 & 4.39 & 4.40 & 14.45 & 15.07 & 15.60 \\
    Inkling-Small~\cite{thinkingmachines2026inkling} & 48.32 & 50.42 & 52.39 & 24.62 & 25.39 & 26.06 & 15.11 & 15.31 & 15.49 & 9.62 & 9.66 & 9.69 & 24.42 & 25.20 & 25.91 \\
    Gemma4-A4B~\cite{gemmateam2026gemma4} & 41.92 & 43.39 & 44.71 & 34.63 & 35.94 & 37.15 & 26.17 & 26.60 & 27.01 & 27.82 & 28.50 & 29.13 & 32.64 & 33.61 & 34.50 \\ \rowcolor{techgray}
    Qwen3.5-A3B~\cite{qwenteam2026qwen35} & 51.85 & 54.24 & 56.54 & 37.62 & 39.29 & 40.82 & 33.42 & 34.47 & 35.46 & \underline{41.90} & \underline{43.75} & \underline{45.51} & 41.20 & 42.94 & 44.58 \\
    \hline
    \multicolumn{16}{l}{\textit{Streaming Video Models (Trained for Streaming Responses)}} \\
    \hline
    VideoLLM-Online~\cite{chen2024videollmonline} & 32.19 & 32.20 & 32.20 & 6.64 & 6.64 & 6.64 & 2.45 & 2.45 & 2.46 & 0.00 & 0.00 & 0.00 & 10.32 & 10.32 & 10.33 \\
    EyeWO~\cite{zhang2025eyeswideopenego} & 38.97 & 40.42 & 41.81 & 4.76 & 4.77 & 4.78 & 3.24 & 3.23 & 3.23 & 0.00 & 0.00 & 0.00 & 11.74 & 12.11 & 12.46 \\
    MMDuet~\cite{wang2024mmduet} & 48.43 & 50.76 & 52.92 & 7.48 & 7.52 & 7.55 & 2.70 & 2.71 & 2.72 & 2.41 & 2.42 & 2.42 & 15.26 & 15.85 & 16.40 \\
    MMDuet2~\cite{wang2026mmduet2} & 50.69 & 56.51 & 61.46 & 31.64 & 32.28 & 32.89 & 30.34 & 32.29 & 33.91 & 14.70 & 14.97 & 15.22 & 31.84 & 34.01 & 35.87 \\
    VideoChat3~\cite{li2026videochat3} & 33.68 & 34.70 & 35.68 & 28.86 & 29.71 & 30.51 & 36.90 & 39.53 & 41.89 & 22.84 & 23.26 & 23.66 & 30.57 & 31.80 & 32.94 \\
    BLIP-Live-Gemma~\cite{pace} & 52.19 & 56.46 & 60.38 & 41.81 & 43.80 & 45.61 & 31.65 & 33.27 & 34.70 & 30.85 & 31.98 & 33.01 & 39.13 & 41.38 & 43.43 \\
    BLIP-Live-Qwen~\cite{pace} & 53.13 & 57.48 & 61.41 & \textbf{43.77} & \textbf{46.05} & \textbf{48.13} & \textbf{40.71} & \textbf{43.11} & \textbf{45.25} & \textbf{46.56} & \textbf{49.67} & \textbf{52.55} & \textbf{46.04} & \textbf{49.08} & \textbf{51.84} \\

    \midrule
\rowcolor{whenblue}
When2Speak + Qwen3.5-A3B
& \withdelta{53.63}{\inc{1.78}}
& \withdelta{58.43}{\inc{4.19}}
& \withdelta{62.75}{\inc{6.21}}
& \withdelta{\underline{43.26}}{\inc{5.64}}
& \withdelta{\underline{45.22}}{\inc{5.93}}
& \withdelta{\underline{47.08}}{\inc{6.26}}
& \withdelta{36.45}{\inc{3.03}}
& \withdelta{37.11}{\inc{2.64}}
& \withdelta{37.72}{\inc{2.26}}
& \withdelta{37.77}{\dec{4.13}}
& \withdelta{39.44}{\dec{4.31}}
& \withdelta{40.96}{\dec{4.55}}
& \withdelta{\underline{42.78}}{\inc{1.58}}
& \withdelta{45.05}{\inc{2.11}}
& \withdelta{47.13}{\inc{2.55}} \\ \midrule
\rowcolor{whenblue}
When2Speak + GPT-5.6-Sol
& \withdelta{55.06}{\dec{2.56}}
& \withdelta{59.51}{\dec{0.84}}
& \withdelta{\textbf{63.57}}{\inc{0.70}}
& \withdelta{38.03}{\inc{7.02}}
& \withdelta{39.61}{\inc{7.58}}
& \withdelta{41.10}{\inc{8.18}}
& \withdelta{37.72}{\dec{1.03}}
& \withdelta{38.48}{\dec{2.46}}
& \withdelta{39.19}{\dec{3.55}}
& \withdelta{36.74}{\inc{3.15}}
& \withdelta{38.38}{\inc{3.57}}
& \withdelta{39.85}{\inc{3.95}}
& \withdelta{41.89}{\inc{1.65}}
& \withdelta{44.00}{\inc{1.97}}
& \withdelta{45.93}{\inc{2.32}} \\ \midrule
\rowcolor{whenblue}
When2Speak + Gemini-3.8-Flash
& \withdelta{52.94}{\inc{1.72}}
& \withdelta{57.26}{\inc{3.42}}
& \withdelta{61.20}{\inc{5.05}}
& \withdelta{40.78}{\inc{21.66}}
& \withdelta{42.61}{\inc{23.17}}
& \withdelta{44.33}{\inc{24.62}}
& \withdelta{38.23}{\inc{7.67}}
& \withdelta{39.29}{\inc{7.51}}
& \withdelta{40.26}{\inc{7.50}}
& \withdelta{39.04}{\inc{38.71}}
& \withdelta{41.27}{\inc{40.94}}
& \withdelta{43.22}{\inc{42.89}}
& \withdelta{42.75}{\inc{17.44}}
& \withdelta{\underline{45.11}}{\inc{18.76}}
& \withdelta{\underline{47.25}}{\inc{20.01}} \\
\bottomrule
\end{tabular}%
}
\end{table*}

\begin{table*}[t]
\centering
\caption{\textbf{ESTP-Bench Explicit Proactive.} PAUC-F at $\omega=0.5$ with GPT-4.1 judgments. Baseline values are retained from BLIP-Live~\cite{pace}; bold and underline mark the best and second-best scores. Categories are Object Recognition~(OR), Attribute Perception~(AP), Text-Rich Understanding~(TRU), Object Localization~(OL), Object State Change Recognition~(OSC), Ego Object Localization~(EOL), Ego Object State Change Recognition~(EOSC), and Action Recognition~(AR). We train on ESTP-IT and evaluate on ESTP-Bench.}
\label{tab:estp_paucf}
\small
\renewcommand{\arraystretch}{1.2}
\setlength{\tabcolsep}{1.0em}
\scalebox{0.75}{
\begin{tabular}{l|lllllllll}
    \toprule
    Model & OR & AP & TRU & OL & OSC & EOL & EOSC & AR & All \\
    \hline
    \hline
    \multicolumn{10}{l}{\textit{Proprietary Models}} \\
    \hline
    GPT-4.1~\cite{openai2025gpt41} & 20.12 & 26.88 & 23.57 & 23.60 & 17.89 & 19.71 & 19.51 & 24.01 & 21.91 \\
    GPT-4.1-mini~\cite{openai2025gpt41} & 21.80 & 27.41 & 27.04 & \underline{31.39} & 19.48 & 26.51 & 18.17 & 21.81 & 24.20 \\
    Gemini-2.5-Pro~\cite{geminiteam2025gemini25} & \underline{25.36} & 27.14 & \textbf{34.53} & 30.14 & 21.01 & 19.36 & 18.94 & 22.89 & 24.92 \\
    Gemini-2.5-Flash~\cite{geminiteam2025gemini25} & 9.44 & 15.67 & 19.02 & 9.40 & 9.22 & 8.04 & 7.62 & 12.98 & 11.42 \\
    \hline
    \multicolumn{10}{l}{\textit{Open-Weight Models (No Streaming Video Training)}} \\
    \hline
    Molmo2 8B~\cite{clark2026molmo2} & 8.84 & 11.18 & 13.01 & 4.93 & 3.98 & 5.57 & 3.25 & 8.04 & 7.35 \\
    MiniCPM-V 4.5~\cite{yu2026minicpmv} & 6.75 & 9.35 & 3.20 & 8.10 & 4.11 & 6.32 & 3.98 & 6.38 & 6.02 \\
    Inkling-Small~\cite{thinkingmachines2026inkling} & 10.28 & 14.11 & 10.45 & 13.27 & 9.08 & 10.91 & 8.12 & 12.25 & 11.06 \\
    Gemma4-A4B~\cite{gemmateam2026gemma4} & 11.05 & 16.90 & 15.59 & 14.07 & 7.52 & 11.16 & 6.41 & 10.33 & 11.63 \\ \rowcolor{techgray}
    Qwen3.5-A3B~\cite{qwenteam2026qwen35} & 23.88 & 27.17 & 23.07 & 29.78 & 29.24 & 23.10 & 29.87 & 23.47 & 26.20 \\
    \hline
    \multicolumn{10}{l}{\textit{Streaming Video Models (Trained for Streaming Responses)}} \\
    \hline
    VideoLLM-Online~\cite{chen2024videollmonline} & 0.73 & 0.08 & 0.05 & 0.33 & 1.19 & 0.45 & 0.45 & 2.53 & 0.73 \\
    EyeWO~\cite{zhang2025eyeswideopenego} & 10.86 & 7.08 & 3.43 & 10.72 & 7.16 & 10.20 & 4.56 & 11.23 & 8.16 \\
    MMDuet~\cite{wang2024mmduet} & 1.91 & 2.96 & 0.72 & 3.24 & 3.83 & 3.06 & 2.43 & 6.22 & 3.05 \\
    MMDuet2~\cite{wang2026mmduet2} & 15.47 & 20.89 & 14.15 & 14.74 & 11.32 & 11.50 & 10.43 & 10.17 & 13.58 \\
    VideoChat3~\cite{li2026videochat3} & 12.63 & 16.71 & 13.07 & 19.83 & 12.08 & 17.19 & 12.76 & 11.65 & 14.49 \\
    BLIP-Live-Gemma~\cite{pace} & 20.23 & 25.97 & 30.06 & 29.83 & 20.89 & 24.41 & 17.73 & 21.28 & 23.80 \\
    BLIP-Live-Qwen~\cite{pace} & 24.62 & \textbf{31.77} & \underline{30.47} & 29.08 & \underline{30.82} & \underline{27.84} & \textbf{31.64} & \underline{24.24} & \underline{28.81} \\
    \midrule
\rowcolor{whenblue}
When2Speak + Qwen3.5-A3B
& \textbf{27.40}\inc{3.52}
& \underline{30.70}\inc{3.53}
& 26.18\inc{3.11}
& \textbf{32.71}\inc{2.93}
& \textbf{30.99}\inc{1.75}
& \textbf{28.40}\inc{5.30}
& \underline{31.23}\inc{1.36}
& \textbf{24.31}\inc{0.84}
& \textbf{28.99}\inc{2.79} \\
\bottomrule
\end{tabular}%
}
\end{table*}

\begin{table}[t]
\centering
\caption{\textbf{StreamingBench PO and PO-I.} 
Time accuracy under the original PO protocol and BLIP-Live's interactive PO-I extension. Bold and underline mark the best and second-best scores. 
}
\label{tab:streaming_po}
\small
\setlength{\tabcolsep}{1.4em}
\renewcommand{\arraystretch}{1.1}
\scalebox{0.90}{
\begin{tabular}{lll}
\toprule
Model & PO & PO-I \\
\midrule
Gemini 1.5 Pro~\cite{geminiteam2024gemini15} & \textbf{45.1} & -- \\
GPT-4o~\cite{openai2024gpt4o} & \underline{39.2} & -- \\
Claude 3.5 Sonnet~\cite{anthropic2024claude35} & 35.3 & -- \\ \midrule
VideoLLM-Online~\cite{chen2024videollmonline} & 1.96 & -- \\
VITA-1.5~\cite{fu2025vita15} & 25.5 & -- \\
Dispider~\cite{qian2025dispider} & 25.3 & -- \\
InternVL2~\cite{opengvlab2024internvl2} & 20.5 & -- \\
MiniCPM-o 2.6~\cite{openbmb2025minicpmo} & 29.4 & \underline{30.3} \\
MMDuet2~\cite{wang2026mmduet2} & 34.7 & 5.95 \\
VideoChat3~\cite{li2026videochat3} & 9.80 & 18.4 \\
Gemma4-A4B~\cite{gemmateam2026gemma4} & 36.8 & \textbf{38.9} \\ \rowcolor{techgray}
Qwen3.5-A3B~\cite{qwenteam2026qwen35} & 25.2 & 15.1 \\
\midrule
\rowcolor{whenblue}
When2Speak + Qwen3.5-A3B
& 32.8\inc{7.6}
& 28.1\inc{13.0} \\
\bottomrule
\end{tabular}
}
\end{table}

\section{Experiments}
\label{sec:experiments}
In our experiments, we address three questions:
\begin{enumerate}[leftmargin=2.0em]
\item Can Jev-style selectors improve response control?
\item Can they operate with unseen response generators?
\item Can they provide inference efficiency? 
\end{enumerate}

\noindent We first describe our experimental setup, including the training datasets and evaluation protocols.

\subsection{Experimental Setup}

\paragraph{Training Data.}
We initialize the selector on the BLIP-Live-780K \cite{pace} training split. 
RL tuning uses $10,240$ videos, half from BLIP-Live-780K \cite{pace} and half from ESTP-IT \cite{zhang2025eyeswideopenego}. 
The combined training data contain a mixture of web-style exocentric data and egocentric data. All training data have been deduplicated against the downstream evaluation datasets.

\paragraph{Evaluation Protocols.}
For ProactiveVideoQA, we report GPT-4.1 judged PAUC-F on WEB, EGO, TV, and VAD following~\citet{pace}. The four subsets cover general web, first-person, television series, and anomaly-detection videos. We report results for $\omega\in\{0,0.5,1\}$ following~\citet{wang2025proactivevqa}.
For ESTP-Bench, we report results on the Explicit Proactive categories using the PAUC-F metric following~\citet{pace}. 
For StreamingBench~\cite{lin2024streamingbench}, we report task time accuracy for Proactive Output (PO) and the interactive PO-I task extension introduced by~\citet{pace}. PO-I allows requests to change within a stream. These benchmark-specific scores are distinct from PAUC-F and are presented in their own table rather than averaged with judged interaction scores.

\paragraph{Implementation Details.}
Our primary selector uses Qwen3.5-2B with a 256-dimensional contextual pointer. Decoder adaptation uses rank-64 LoRA with scale 128; base and vision weights stay frozen. Observations use 1 FPS, 384-pixel frames, 144 visual tokens per frame, up to 32 recent frames, and the timestamped interaction history $M_t$, which retains prior actions, answers, and coverage outside the visual window. The answer backend is the frozen Qwen3.5-35B-A3B, with greedy generation and a 96-token answer cap, chosen to allow direct comparison against results from prior work \cite{pace}.
Our SFT stage uses action cross-entropy with AdamW, head/LoRA learning rates $10^{-4}/2\times10^{-6}$, and clipping at 1.0. 
RL samples $K=4$ complete trajectories for each of eight episodes per update and takes one optimizer step per fresh collection. 
Head/LoRA learning rates are $10^{-5}/10^{-6}$, with $\beta=0.02$, $\eta=0.001$, weight decay 0.01, and clipping at 1.0. 
The supervised-anchor coefficient is $\lambda=0.0035140821$. 
Dropout is disabled consistently during collection and likelihood replay. 
All model training and inference use a single node containing eight H200 GPUs. 

\begin{table*}[t]
\centering
\caption{\textbf{Inference Speedup.}
We evaluate local inference speedup of our \method with the Qwen3.5-A3B answer generator.
The baseline Qwen3.5-A3B uses the optimized harness from BLIP-Live \cite{pace}. 
Times are wall-clock times from our evaluations across the full benchmark performed on the same node.
Mean PAUC-F is at $\omega=0.5$.}
\label{tab:qwen_latency}
\small
\setlength{\tabcolsep}{0.7em}
\renewcommand{\arraystretch}{1.15}
\begin{tabular}{lccccccc}
\toprule
Benchmark &
\begin{tabular}{@{}c@{}}Qwen-only\\time/example\end{tabular} &
\begin{tabular}{@{}c@{}}\method\\time/example\end{tabular} &
\begin{tabular}{@{}c@{}}Time\\reduction\end{tabular} &
Speedup &
\begin{tabular}{@{}c@{}}Baseline\\mean PAUC-F\end{tabular} &
\begin{tabular}{@{}c@{}}\method\\mean PAUC-F\end{tabular} &
\begin{tabular}{@{}c@{}}PAUC-F\\gain\end{tabular} \\
\midrule
ProactiveVideoQA \cite{wang2025proactivevqa} & 328 s & 36.6 s & 88.8\% & 9.0$\times$ & 42.94 & 45.05 & $+2.11$ \\
ESTP-Bench Explicit \cite{zhang2025eyeswideopenego} & 638 s & 80.7 s & 87.3\% & 7.9$\times$ & 26.20 & 28.99 & $+2.79$ \\
\bottomrule
\end{tabular}
\end{table*}

\begin{table*}[t]
\centering
\caption{\textbf{Reduced Token Consumption.}
We report token totals over the full ProactiveVideoQA benchmark (WEB, EGO, TV, and VAD splits).
Baseline corresponds to evaluation directly with API model using the harness from BLIP-Live \cite{pace}.
Mean PAUC-F is at $\omega=0.5$.}
\label{tab:token_efficiency}
\small
\setlength{\tabcolsep}{1.1em}
\renewcommand{\arraystretch}{1.1}
\begin{tabular}{lrrrrrr}
\toprule
Backend &
\begin{tabular}{@{}c@{}}Baseline\\tokens\end{tabular} &
\begin{tabular}{@{}c@{}}\method\\tokens\end{tabular} &
\begin{tabular}{@{}c@{}}Token\\reduction\end{tabular} &
\begin{tabular}{@{}c@{}}Baseline\\mean PAUC-F\end{tabular} &
\begin{tabular}{@{}c@{}}\method\\mean PAUC-F\end{tabular} &
\begin{tabular}{@{}c@{}}PAUC-F\\gain\end{tabular} \\
\midrule
GPT-5.6-Sol~\cite{openai2026gpt56} & 205,374,368 & 9,719,138 & 95.3\% & 42.03 & 44.00 & $+1.97$ \\
Gemini-3.8-Flash~\cite{geminiteam2026gemini38flash} & 1,592,160,593 & 53,372,516 & 96.6\% & 26.35 & 45.11 & $+18.76$ \\
\bottomrule
\end{tabular}
\end{table*}

\begin{table}[t]
\centering
\caption{\textbf{SFT versus RL Tuning.}
PAUC-F at $\omega=0.5$ on the full ProactiveVideoQA WEB and EGO subsets containing 500 and 326 samples respectively.
Both checkpoints use the same frozen Qwen3.5-A3B answer backend.
Our RL tuning phase obtains clear performance improvements over our SFT only checkpoint. 
}
\label{tab:sft_rl}
\small
\setlength{\tabcolsep}{1.0em}
\renewcommand{\arraystretch}{1.15}
\begin{tabular}{lcll}
\toprule
Recipe & Steps & WEB & EGO \\
\midrule
SFT & - & 54.69 & 42.73 \\
Bounded Clips & 32 & 55.15\inc{0.46} & 42.31\dec{0.42} \\
Full Episode & 32 & 55.32\inc{0.63} & 43.56\inc{0.83} \\ \rowcolor{whenblue}
Full Episode & 320 & 58.43\inc{3.74} & 45.22\inc{2.49} \\
\bottomrule
\end{tabular}
\end{table}

\subsection{Benchmark Comparisons}

We first evaluate our \method framework on established benchmarks and compare against prior work. 
We summarize these results across \Cref{tab:proactive_videoqa,tab:estp_paucf,tab:streaming_po}.
We evaluate 14 tasks across three benchmarks and our framework (highlighted blue) improves performance on most tasks relative to the corresponding baseline (highlighted gray). All reported results for baselines across these tables align with \citet{pace} and have been separately replicated in our evaluation environment. 

Furthermore, on ProactiveVideoQA (\Cref{tab:proactive_videoqa}), we outperform several recent methods that use backbones with similar parameter counts \cite{li2026videochat3,wang2026mmduet2}. 
Compared to significantly more expensive models such as BLIP-Live-Qwen (over 9x slower inference), our method performs better on some subsets while achieving competitive overall performance. 
On ESTP-Bench, we achieve state-of-the-art results, outperforming all prior methods. 
On the two StreamingBench tasks, we achieve competitive performance against several recent methods and outperform both VideoChat3 and MMDuet2 \cite{li2026videochat3,wang2026mmduet2} on the PO-I task.

\subsection{Transfer to Unseen Generator Models}
We next evaluate how our \method selector integrates with off-the-shelf VLMs acting as the generator, with no generator-specific tuning. 
Our results in \Cref{tab:proactive_videoqa} (bottom two rows) show how \method integrates with both \texttt{GPT-5.6-Sol} \cite{openai2026gpt56} and \texttt{Gemini-3.8-Flash} \cite{geminiteam2026gemini38flash} closed-source API models to achieve clear improvements over directly calling those API models (highlighted in gray).

We also note significant performance improvements over the base API models on the EGO and VAD splits in \Cref{tab:proactive_videoqa}. 
Compared to WEB (18s avg clip length) and TV (76s avg clip length) splits, the EGO (361s avg clip length) and VAD (121s avg clip length) splits contain longer video streams. 
We notice that even strong API models generate highly repetitive and redundant responses as video streams become longer. 
On the other hand, our \method selector model displays a good balance of firing precision for longer videos, which we attribute to our RL tuning stage containing video streams up to 300s. 

In summary, these results show that \method can be integrated with unseen generator models without additional selector tuning. 

\subsection{Inference Efficiency}
Finally, we evaluate the inference cost of \method, with results reported in \Cref{tab:token_efficiency,tab:qwen_latency}.
When integrated with Qwen3.5-A3B, \method achieves speedups of $7.9\times$ and $9.0\times$ on the two evaluated benchmarks, while improving performance over the base models evaluated using BLIP-Live's optimized harnesses~\cite{pace}.
Integration with closed-source API models also yields substantial reductions in token consumption: over 95\% with \texttt{GPT-5.6-Sol} and over 96\% with \texttt{Gemini-3.8-Flash}.

These results show that \method reduces inference costs for proactive streaming video assistance.

\section{Additional Analysis}
\label{sec:analysis}

We analyze two key design choices in \method: the RL tuning stage and the Jev-style selector architecture.

\vspace{-0.5em}
\paragraph{RL Training.}
\Cref{tab:sft_rl} shows the improvements from RL tuning and how whole-episode rollouts improve performance on longer clips, such as those in the EGO subset. Increasing RL training to 320 steps yields additional gains. We observe that these gains plateau between steps 300 and 320, so we stop training at 320 steps.

\begin{table}[t]
\centering
\caption{\textbf{Architecture Ablation.}
We report PAUC-F at $\omega=0.5$ on the ProactiveVideoQA WEB and EGO subsets.
All three selectors share the same Qwen-3.5-2B backbone, supervised training recipe, and frozen Qwen3.5-A3B answer backend.
Deltas are relative to the Jev controller SFT checkpoint.
RL training of the MLP head and token predictor was infeasible with our full recipe due to efficiency constraints, so this comparison uses our \method supervised checkpoint.
}
\label{tab:architecture_variants}
\small
\setlength{\tabcolsep}{1.0em}
\renewcommand{\arraystretch}{1.15}
\begin{tabular}{lll}
\toprule
Recipe & WEB & EGO \\
\midrule
MLP Head & 53.50\dec{1.19} & 40.95\dec{1.78} \\
Token Predictor & 51.32\dec{3.37} & 38.56\dec{4.17} \\
\rowcolor{whenblue} Jev Controller & 54.69 & 42.73 \\
\bottomrule
\end{tabular}
\end{table}

\vspace{-0.5em}
\paragraph{Selector Architecture.}
In \Cref{tab:architecture_variants}, we compare our \method selector (highlighted) with an MLP head and a token predictor.
The MLP head classifies the current state using the representation of the backbone's final token. The token predictor follows VideoLLM-online~\cite{chen2024videollmonline}. 
All methods use the same backbone, supervised training recipe, and frozen Qwen3.5-A3B answer backend.
RL training of the other variants was infeasible under our full training recipe because of efficiency constraints, so we compare supervised checkpoints. 
Our Jev controller benefits from directly comparing contextualized representations of all three actions, providing a richer decision structure than an MLP head or token predictor.

\section{Conclusion}
We present \method, a framework for learning proactive streaming video response decisions with a dedicated Jev-style selector.
A three-action interface separates response control from a frozen answer backend.
Supervised clip training establishes the action policy, while whole-episode RL refines it using the selector's own decisions, generated answers, and PAUC-F aligned rewards.
Our results demonstrate improved response control, transfer to unseen generators without additional tuning, and substantial inference savings.
Together, these findings highlight Jev-style selectors as an effective approach to learning when to speak in proactive streaming video assistance.

\paragraph{Limitations.}
\method trails state-of-the-art methods such as BLIP-Live on some benchmarks.
Transfer to unseen generators without additional tuning also reduces performance on some task subsets.

\section*{LLM Usage Statement}
OpenAI Codex assisted with literature discovery, manuscript organization, drafting and editing, LaTeX preparation, and figure construction. GPT-4.1 supplies semantic judgments for the training reward and evaluation protocol described in the paper. The method uses Qwen vision-language backbones for response selection and answer generation. The authors are responsible for checking the final experimental values, citations, and claims. OpenAI Codex also assisted with research code development, training and evaluation pipeline implementation, debugging, and experiment analysis; the authors reviewed and validated these contributions. \texttt{GPT-5.6-Sol} and \texttt{Gemini-3.8-Flash} served as frozen answer-generation backends in the transfer and token-efficiency experiments.

\section*{Author Contributions}

Kanchana Ranasinghe led the project, formulating the initial idea, building the training pipelines, and running experiments.

\noindent
Artemis Panagopoulou discussed all aspects of the project, performed literature review, and supported most of the paper writing.

\noindent
Wenting Zhao discussed several aspects of the project and provided ideas on response decision models. 

\noindent
Shelby Heinecke, Huan Wang, and Silvio Savarese provided high-level direction. 

\noindent
Honglu Zhou set the research and experimental directions, discussed all technical aspects, and supervised the overall project.

\section*{Acknowledgements}
We thank the broader team at Salesforce AI Research for their support.

{\small
\bibliographystyle{ieeenat_fullname}
\bibliography{references}

@misc{li2026videochat3,
  title={{VideoChat3}: Fully Open Video MLLM for Efficient and Generalist Video Understanding},
  author={Li, Xinhao and Zhu, Yuhan and Zeng, Xiangyu and Dong, Yuhao and Wu, Haoning and Zhang, Zhiqiu and Yang, Yuandong and Ma, Changlian and Zhang, Qingyu and Shi, Yansong and Chen, Xinyu and Chen, Haoran and Huang, Zizheng and Zhang, Jun and Ouyang, Kun and Sui, Lin and Yan, Ziang and Xu, Yicheng and Wang, Chenting and He, Yinan and Zhang, Hongjie and Wang, Yi and Qiao, Yu and Wang, Yali and Liu, Ziwei and Chen, Kai and Wang, Limin},
  year={2026}, eprint={2607.14935}, archivePrefix={arXiv}
}

@article{pace,
  title={BLIP-Live: Balancing Timeliness \& Firing Precision in Proactive Streaming Video Agents},
  author={Ranasinghe, Kanchana and Zhou, Honglu and Reilly, Dominick and Xue, Le and Yang, Shusheng and Niebles, Juan Carlos and Savarese, Silvio and Xu, Ran},
  journal={arXiv preprint arXiv:2611.21553},
  year={2026}
}

@inproceedings{chen2024videollmonline,
  title={{VideoLLM-online}: Online Video Large Language Model for Streaming Video},
  author={Chen, Joya and Lv, Zhaoyang and Wu, Shiwei and Lin, Kevin Qinghong and Song, Chenan and Gao, Difei and Liu, Jia-Wei and Gao, Ziteng and Mao, Dongxing and Shou, Mike Zheng},
  booktitle={Proceedings of the IEEE/CVF Conference on Computer Vision and Pattern Recognition},
  pages={18407--18418}, year={2024}
}

@misc{wang2025proactivevqa,
  title={{ProactiveVideoQA}: A Comprehensive Benchmark Evaluating Proactive Interactions in Video Large Language Models},
  author={Wang, Yueqian and Meng, Xiaojun and Wang, Yifan and Zhang, Huishuai and Zhao, Dongyan},
  year={2025}, eprint={2507.09313}, archivePrefix={arXiv}
}

@misc{jevany,
  title={{JevAny}: Open Infrastructure for System 1 Decision Models},
  author={{JevAny contributors}},
  howpublished={Software repository},
  year={2026},
  note={Repository: SimpleJev/JevAny; revision b273aea682e5b748a2605808e52ccafb7a378924. Accessed November 2, 2026}
}

@inproceedings{zhang2025eyeswideopenego,
  title={Eyes Wide Open: Ego Proactive {Video-LLM} for Streaming Video},
  author={Yulin Zhang and Cheng Shi and Yang Wang and Sibei Yang},
  booktitle={Advances in Neural Information Processing Systems},
  year={2025},
  doi={10.52202/085713-0453},
}

@article{lin2024streamingbench,
  title={StreamingBench: Assessing the Gap for MLLMs to Achieve Streaming Video Understanding},
  author={Junming Lin and Zheng Fang and Chi Chen and Zihao Wan and Fuwen Luo and Peng Li and Yang Liu and Maosong Sun},
  journal={arXiv preprint arXiv:2411.03628},
  year={2024},
}

@inproceedings{wang2025streambridge,
 title={StreamBridge: Turning Your Offline Video Large Language Model into a Proactive Streaming Assistant},
 author={Wang, Haibo and Feng, Bo and Lai, Zhengfeng and Xu, Mingze and Li, Shiyu and Ge, Weifeng and Dehghan, Afshin and Cao, Meng and Huang, Ping},
 booktitle={Advances in Neural Information Processing Systems}, year={2025}, eprint={2505.05467}
}

@inproceedings{qian2025dispider,
 title={Dispider: Enabling Video LLMs with Active Real-Time Interaction via Disentangled Perception, Decision, and Reaction},
 author={Qian, Rui and Ding, Shuangrui and Dong, Xiaoyi and Zhang, Pan and Zang, Yuhang and Cao, Yuhang and Lin, Dahua and Wang, Jiaqi},
 booktitle={Proceedings of the IEEE/CVF Conference on Computer Vision and Pattern Recognition}, year={2025}, eprint={2501.03218}
}

@inproceedings{wang2026mmduet2,
 title={MMDuet2: Enhancing Proactive Interaction of Video MLLMs with Multi-Turn Reinforcement Learning},
 author={Wang, Yueqian and Liu, Songxiang and Wang, Disong and Xu, Nuo and Wan, Guanglu and Zhang, Huishuai and Zhao, Dongyan},
 booktitle={International Conference on Learning Representations}, year={2026}, eprint={2512.06810}
}

@misc{zheng2026emgarde,
 title={Em-Garde: A Propose-Match Framework for Proactive Streaming Video Understanding},
 author={Zheng, Yikai and Ding, Xin and Yang, Yifan and Jiang, Shiqi and Wu, Hao and Zhang, Qianxi and Wang, Weijun and Cao, Ting and Liu, Yunxin},
 year={2026}, eprint={2603.19054}, archivePrefix={arXiv}
}

@misc{li2026streampro,
 title={StreamPro: From Reactive Perception to Proactive Decision-Making in Streaming Video},
 author={Li, Ao and Xiao, Zihan and Yue, Zihao and Xu, Boshen and Yao, Linli and Li, Jiaze and Fu, Pei and Ju, Jianzhong and Luan, Jian and Jin, Qin},
 year={2026}, eprint={2605.16381}, archivePrefix={arXiv}
}

@misc{tian2026syncpro,
 title={SyncPro: Synchronous Reasoning and Responding for Proactive Streaming Video Understanding},
 author={Tian, Xueyun and Xu, Bingbing and Liu, Jiaming and Yu, Jinpeng and Shi, Yang and Zhao, Yu and Huang, Ruihua and Wang, Yuanzhuo and Shen, Huawei},
 year={2026}, eprint={2610.32132}, archivePrefix={arXiv}
}

@inproceedings{ahmadian2024rloo,
 title={Back to Basics: Revisiting REINFORCE-Style Optimization for Learning from Human Feedback in LLMs},
 author={Ahmadian, Arash and Cremer, Chris and Gall{\'e}, Matthias and Fadaee, Marzieh and Kreutzer, Julia and Pietquin, Olivier and {\"U}st{\"u}n, Ahmet and Hooker, Sara},
 booktitle={Proceedings of the 62nd Annual Meeting of the Association for Computational Linguistics (Volume 1: Long Papers)},
 year={2024}, pages={12248--12267}, url={https://aclanthology.org/2024.acl-long.662/}
}

@misc{chatterjee2026dontpause,
 title={Don't Pause! Every Prediction Matters in a Streaming Video},
 author={Chatterjee, Dibyadip and Pang, Zhanzhong and Sener, Fadime and Song, Yale and Yao, Angela},
 year={2026}, eprint={2604.24317}, archivePrefix={arXiv}
}

@misc{wang2026provmem,
 title={ProV-Mem: Proactive Memory for Streaming Video Question Answering},
 author={Wang, Bingbing and Li, Jing and Gao, Han and Lin, Yishi and Xu, Ruifeng and He, Peng},
 year={2026}, eprint={2610.23998}, archivePrefix={arXiv}
}

@inproceedings{wang2024mmduet,
  title={{VideoLLM} Knows When to Speak: Enhancing Time-Sensitive Video Comprehension with Video-Text Duet Interaction Format},
  author={Wang, Yueqian and Meng, Xiaojun and Wang, Yuxuan and Liang, Jianxin and Wei, Jiansheng and Zhang, Huishuai and Zhao, Dongyan},
  booktitle={Findings of the Association for Computational Linguistics: EMNLP 2025},
  pages={6338--6359}, year={2025},
  doi={10.18653/v1/2025.findings-emnlp.336},
  url={https://aclanthology.org/2025.findings-emnlp.336/}
}

@misc{dong2026turnwise,
  title={Turns Matter: Advancing Streaming Video {RL} via Turn-Level Credit},
  author={Dong, Shuai and Tian, Kanghui and Chen, Linghan and Shao, Wenqi and Wu, Hongrui and Hou, Haowen and Zhu, Yongfu and Wang, Xuehui and Wang, Ziyue and Liu, Wenpu and Xie, Weichu and Xu, Yuqi and Wang, Congcong and Tuo, Kaiwen and Ma, Caoyuan and Wu, Taiqiang and Zhao, Ji and Chang, Wenzheng and Wang, Dianyi and Wang, Siyuan and Wei, Zhongyu and Qiao, Yu and Wang, Jiaqi},
  year={2026}, eprint={2611.06728}, archivePrefix={arXiv},
  url={https://arxiv.org/abs/2611.06728}
}

@misc{zhu2026videojev,
  title={{VideoJev}: System One Model for Video Understanding and Interaction},
  author={Zhu, Yuhan and Zeng, Xiangyu and Si, Qingyi and Yang, Chenxu and Li, Yifei and Qin, Luozheng and Zhou, Junhao and Yao, Dingyu and Zhang, Jun and Qin, Chuanyu and Zhang, Zhiqiu and Yang, Yuandong and Xu, Yuqi and Zhang, Tianyu and Guo, Hongcheng and Wang, Jiaqi and Duan, Nan and Wang, Limin},
  year={2026}, eprint={2610.18615}, archivePrefix={arXiv},
  url={https://arxiv.org/abs/2610.18615}
}

@misc{yu2026visualjev,
  title={{Visual Jev}: Accurate and Efficient Decisions from Shared Visual Context},
  author={Yu, Guanxu and Yao, Yuhang},
  year={2026}, eprint={2609.25845}, archivePrefix={arXiv},
  url={https://arxiv.org/abs/2609.25845}
}

@misc{zhou2026pixeljev,
  title={From Text Decisions to Pixels: An Study of {Jev}-Style Visual Choice Model},
  author={Zhou, Xunlan and Yang, Xianliang and Zhao, Li},
  year={2026}, eprint={2609.29283}, archivePrefix={arXiv},
  url={https://arxiv.org/abs/2609.29283}
}

@misc{chen2026robojev,
  title={{RoboJev}: An Open Vision-Language Judge for Robot Success Detection},
  author={Chen, Josef Liyanjun},
  year={2026}, eprint={2610.33718}, archivePrefix={arXiv},
  url={https://arxiv.org/abs/2610.33718}
}

@misc{wang2026jevvla,
  title={{JevVLA}: Jev-Inspired Energy-Based Adaptation for Vision-Language-Action Policies},
  author={Wang, Wei and Zhang, Wenqiao and Lv, Zheqi and Dong, Zheng and Niu, Yingjie and Zhu, Jiaqi and Xiao, Jun and Li, Chao and Zhuang, Yueting},
  year={2026}, eprint={2610.35010}, archivePrefix={arXiv},
  url={https://arxiv.org/abs/2610.35010}
}

@misc{vllmsr2026d3mini,
  title={{d3-mini}: A Multimodal Foundation Decision Model},
  author={{vLLM Semantic Router Team}},
  year={2026},
  howpublished={\url{https://huggingface.co/vllm-sr/d3-mini}},
  note={Decision 3.0 model card}
}

@misc{chen2026clef,
  title={Introducing {Clef}: Our Open-Source Decision Models, and New {RL} Fine-Tuning Platform},
  author={Chen, Michelle and Reneau, Alex and Flansburg, Kevin},
  year={2026},
  howpublished={\url{https://blog.cloudflare.com/clef-decision-models/}},
  note={October 1, 2026. {Clef-Flash} is the 9B release}
}

@misc{openai2025gpt41,
  title={Introducing {GPT-4.1} in the {API}},
  author={{OpenAI}},
  year={2025},
  howpublished={\url{https://openai.com/index/gpt-4-1/}},
  note={April 14, 2025}
}

@misc{openai2026gpt56,
  title={{GPT-5.6} System Card},
  author={{OpenAI}},
  year={2026},
  howpublished={\url{https://deploymentsafety.openai.com/gpt-5-6}},
  note={July 9, 2026}
}

@misc{geminiteam2025gemini25,
  title={Gemini 2.5: Pushing the Frontier with Advanced Reasoning, Multimodality, Long Context, and Next Generation Agentic Capabilities},
  author={{Gemini Team}},
  year={2025}, eprint={2507.06261}, archivePrefix={arXiv},
  url={https://arxiv.org/abs/2507.06261}
}

@misc{geminiteam2026gemini31pro,
  title={Gemini 3.1 Pro Model Card},
  author={{Google DeepMind}},
  year={2026},
  howpublished={\url{https://deepmind.google/models/model-cards/gemini-3-1-pro/}},
  note={February 19, 2026}
}

@misc{geminiteam2026gemini35flashlite,
  title={Gemini 3.5 Flash-Lite Model Card},
  author={{Google DeepMind}},
  year={2026},
  howpublished={\url{https://deepmind.google/models/model-cards/gemini-3-5-flash-lite/}},
  note={July 21, 2026}
}

@misc{geminiteam2026gemini38flash,
  title={Gemini 3.8 Flash Model Card},
  author={{Google DeepMind}},
  year={2026},
  howpublished={\url{https://deepmind.google/models/model-cards/gemini-3-8-flash/}},
  note={September 2, 2026}
}

@misc{clark2026molmo2,
  title={{Molmo2}: Open Weights and Data for Vision-Language Models with Video Understanding and Grounding},
  author={Clark, Christopher and Zhang, Jieyu and Ma, Zixian and Park, Jae Sung and Salehi, Mohammadreza and Tripathi, Rohun and Lee, Sangho and Ren, Zhongzheng and Kim, Chris Dongjoo and Yang, Yinuo and Shao, Vincent and Yang, Yue and Huang, Weikai and Gao, Ziqi and Anderson, Taira and Zhang, Jianrui and Jain, Jitesh and Stoica, George and Han, Winson and Farhadi, Ali and Krishna, Ranjay},
  year={2026}, eprint={2601.10611}, archivePrefix={arXiv},
  url={https://arxiv.org/abs/2601.10611}
}

@inproceedings{yu2026minicpmv,
  title={{MiniCPM-V} 4.5: Cooking Efficient {MLLMs} via Architecture, Data, and Training Recipe},
  author={Yu, Tianyu and Wang, Zefan and Wang, Chongyi and Huang, Fuwei and Ma, Wenshuo and He, Zhihui and Cai, Tianchi and Chen, Weize and Huang, Yuxiang and Zhao, Ranchi and Xu, Bokai and Cui, Junbo and Xu, Yingjing and Ruan, Liqing and Zhang, Luoyuan and Liu, Hanyu and Tang, Jingkun and Liu, Hongyuan and Guo, Qining and Hu, Wenhao and He, Bingxiang and Zhou, Jie and Cai, Jie and Qi, Ji and Guo, Zonghao and Chen, Chi and Zeng, Guoyang and Li, Yuxuan and Cui, Ganqu and Ding, Ning and Han, Xu and Yao, Yuan and Liu, Zhiyuan and Sun, Maosong},
  booktitle={Proceedings of the IEEE/CVF Conference on Computer Vision and Pattern Recognition},
  pages={11704--11715}, year={2026}
}

@misc{thinkingmachines2026inkling,
  title={Introducing {Inkling-Small}},
  author={{Thinking Machines Lab}},
  year={2026},
  howpublished={\url{https://thinkingmachines.ai/news/inkling-small/}},
  note={July 30, 2026}
}

@misc{gemmateam2026gemma4,
  title={Gemma 4 Technical Report},
  author={{Gemma Team}},
  year={2026}, eprint={2607.02770}, archivePrefix={arXiv},
  url={https://arxiv.org/abs/2607.02770}
}

@misc{qwenteam2026qwen35,
  title={{Qwen3.5}: Towards Native Multimodal Agents},
  author={{Qwen Team}},
  year={2026},
  howpublished={\url{https://qwen.ai/blog?id=qwen3.5}},
  note={February 2026}
}

@article{geminiteam2024gemini15,
  title={Gemini 1.5: Unlocking Multimodal Understanding across Millions of Tokens of Context},
  author={{Gemini Team}},
  journal={arXiv preprint arXiv:2403.05530},
  year={2024}
}

@article{openai2024gpt4o,
  title={{GPT-4o} System Card},
  author={{OpenAI}},
  journal={arXiv preprint arXiv:2410.21276},
  year={2024}
}

@misc{anthropic2024claude35,
  title={Claude 3.5 Sonnet Model Card Addendum},
  author={{Anthropic}},
  year={2024},
  howpublished={\url{https://www-cdn.anthropic.com/fed9cc193a14b84131812372d8d5857f8f304c52/Model_Card_Claude_3_Addendum.pdf}}
}

@misc{fu2025vita15,
  title={{VITA-1.5}: Towards {GPT-4o} Level Real-Time Vision and Speech Interaction},
  author={Fu, Chaoyou and Lin, Haojia and Wang, Xiong and Zhang, Yi-Fan and Shen, Yunhang and Liu, Xiaoyu and Cao, Haoyu and Long, Zuwei and Gao, Heting and Li, Ke and Ma, Long and Zheng, Xiawu and Ji, Rongrong and Sun, Xing and Shan, Caifeng and He, Ran},
  year={2025}, eprint={2501.01957}, archivePrefix={arXiv}
}

@misc{opengvlab2024internvl2,
  title={{InternVL2}: Better than the Best---Expanding Performance Boundaries of Open-Source Multimodal Models with the Progressive Scaling Strategy},
  author={{OpenGVLab}},
  year={2024},
  howpublished={\url{https://internvl.github.io/blog/2024-07-02-InternVL-2.0/}}
}

@misc{openbmb2025minicpmo,
  title={{MiniCPM-o} 2.6: A {GPT-4o} Level {MLLM} for Vision, Speech, and Multimodal Live Streaming on Your Phone},
  author={{OpenBMB}},
  year={2025},
  howpublished={\url{https://openbmb.notion.site/MiniCPM-o-2-6-A-GPT-4o-Level-MLLM-for-Vision-Speech-and-Multimodal-Live-Streaming-on-Your-Phone-185ede1b7a558042b5d5e45e6b237da9}},
  note={January 24, 2025}
}
}

\clearpage
\maketitlesupplementary
\appendix

\section{Additional Experiments}

\paragraph{Existing decision models as controller.}

Recent works explore decision models for video understanding tasks, but do not focus on streaming or proactive tasks.
VideoJev \cite{zhu2026videojev} is trained for multiple choice QnA (MCQ) and temporal grounding in video tasks, by scoring the MCQ options or video timestamp intervals (for grounding). 
Visual Jev \cite{yu2026visualjev} focuses on image understanding and is trained similarly but for image MCQ tasks. 
In contrast, d3-mini \cite{vllmsr2026d3mini} and Clef-Flash \cite{chen2026clef} are general-purpose decision models that support multimodal inputs, which includes videos. 

These models are strong candidates for comparison with our \method model, using their decision ability as a controller for the proactive streaming video tasks that we explore. We connect each of these models to the same answer generator that we use with our \method, and evaluate the WEB and EGO tasks of ProactiveVideoQA \cite{wang2025proactivevqa}. 

We report these results in \Cref{tab:supp_zero_shot_decision_models}. 
All 5 methods use the same answer generator and evaluate protocols allowing fair comparison. 
Both VideoJev \cite{zhu2026videojev} and Visual Jev \cite{yu2026visualjev} use Qwen3-4B as their base model for the controller, while we use the Qwen3-2B (of the same family). 
We note that for longer video tasks (EGO), their performance drops drastically as they fail to understand the need to stay silent for long durations. 
Interestingly, more general purpose d3-mini \cite{vllmsr2026d3mini} and Clef-Flash \cite{chen2026clef} showcase stronger performance on both splits, and performs meaningfully on the longer videos in EGO. 
Nevertheless, our method outperforms all these prior models while using a smaller backbone of 2B parameters. 

Every row in \Cref{tab:supp_zero_shot_decision_models} uses the same three response actions, causal interaction history, visual
windows, judging protocol, and frozen answer backend, isolating the effect of the decision model as controller.
For Visual Jev, given its single image input, the visual window is provided as a single image containing the 32 frames in a grid.

\begin{table}[t]
\centering
\caption{\textbf{Zero-shot Decision Model Comparison.}
We report PAUC-F on WEB and EGO for each value of $\omega$.
All methods use the same frozen Qwen3.5-35B-A3B model as the answer backend; only the response-decision model changes.
Inference and evaluation protocols are identical for all methods. 
We use the official pretrained checkpoint for the four prior works. 
}
\label{tab:supp_zero_shot_decision_models}
\vspace{-0.5em}
\small
\setlength{\tabcolsep}{2.6pt}
\renewcommand{\arraystretch}{1.12}
\resizebox{\columnwidth}{!}{%
\begin{tabular}{l c ccc ccc}
\toprule
& & \multicolumn{3}{c}{WEB} & \multicolumn{3}{c}{EGO} \\
\cmidrule(lr){3-5}\cmidrule(lr){6-8}
Model & Params & $\omega{=}0$ & $\omega{=}0.5$ & $\omega{=}1$ & $\omega{=}0$ & $\omega{=}0.5$ & $\omega{=}1$ \\
\midrule
VideoJev-4B~\cite{zhu2026videojev} & 4B & 25.74 & 26.50 & 27.14 & 2.54 & 2.54 & 2.55 \\
Visual Jev 4B~\cite{yu2026visualjev} & 4B & 26.88 & 27.69 & 28.39 & 3.85 & 3.86 & 3.87 \\
d3-mini~\cite{vllmsr2026d3mini} & 4B & 41.57 & 43.29 & 44.85 & 29.70 & 30.70 & 31.62 \\
Clef-Flash~\cite{chen2026clef} & 9B & 38.79 & 40.32 & 41.70 & 22.11 & 22.46 & 22.79 \\
\rowcolor{whenblue}
\method & 2B & 53.63 & 58.43 & 62.75 & 43.26 & 45.22 & 47.08 \\
\bottomrule
\end{tabular}%
}
\end{table}

\section{Background: Jev-Style Response Decisions}
\label{sec:jev_background}

Jev-style models turn a multimodal context and a finite set of candidate
decisions into one learned score per candidate.  The central object is the
decision score, rather than an autoregressively generated answer.  Earlier
Jev-style work realizes this idea through language-model logits,
task-specific heads, learned energies, or contextual pointers across visual
classification, video understanding, and robot decision tasks
\cite{jevany,yu2026visualjev,zhou2026pixeljev,zhu2026videojev,
chen2026robojev,wang2026jevvla}.  We use the JevAny-style contextual pointer
because response control has a small, explicit action set and must run at
every observation.  The answer backend remains responsible for open-ended
language only after the controller selects \respond.

\begin{figure}[t]
\centering
\includegraphics[page=1,width=\columnwidth]{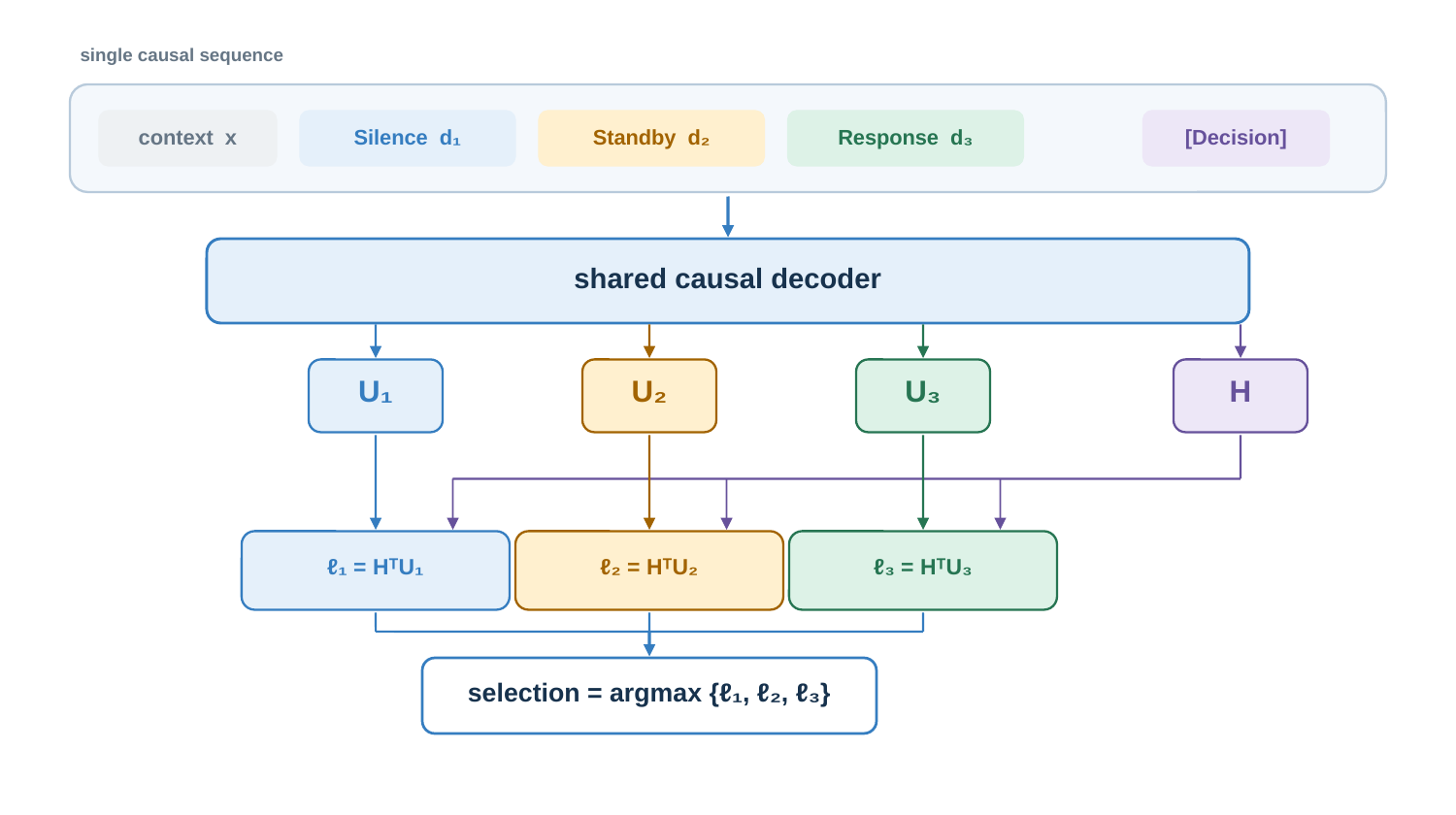}
\vspace{-0.15cm}
\includegraphics[page=2,width=\columnwidth]{figures/jev_controller_storyboard_figure.pdf}
\caption{\textbf{Jev-style action selection.} (Top) The decision state scores
three contextual option states, and inference selects the largest score.
(Bottom) Supervised response-decision learning, used for SFT and as an anchor during RL, applies action cross-entropy to the corresponding softmax
distribution.}
\label{fig:jev_selector_background}
\end{figure}

Figure~\ref{fig:jev_selector_background} summarizes the generic inference and
training paths.

\paragraph{Contextual candidates and the shared decoder.}
For each observation $x_t$, the selector serializes descriptions of \silence,
\textsc{Standby}, and \respond, followed by a decision marker.  The shared multimodal
decoder processes the observation, all three candidate descriptions, and the
marker in one causal pass.  At the end of candidate $a$, it produces
$u_{t,a}$; at the marker, it produces $h_t^\star$.  The JevAny-style pointer
then computes
\begin{NoHyper}
\begin{equation}
 \ell_{t,a}=\frac{(W_qh_t^\star)^\top(W_ku_{t,a})}{\sqrt d},
 \qquad
 \pi_\theta(a\mid x_t)=\operatorname{softmax}_a(\ell_t).
 \tag{5, repeated}
\end{equation}
\end{NoHyper}
where $W_k$ and $W_q$ project into a $d$-dimensional pointer space.  The
candidate states are contextual: each one depends on the standing request,
causal video, interaction history, and preceding serialized text.  The
softmax converts the three compatibility scores into the training policy
$\pi_\theta$.  Thus, the selector obtains all action scores from one decoder
pass without decoding an action string or maintaining a separate decoder for
each action.

At evaluation, the response controller selects the highest-scoring action
directly:
\begin{NoHyper}
\begin{equation}
 a_t=\arg\max_{a\in\mathcal A}\ell_{t,a}.
 \tag{6, repeated}
\end{equation}
\end{NoHyper}
This is the raw learned argmax.  No action-logit offset, response margin,
threshold, temperature calibration, cooldown, permutation averaging, or
other score correction modifies the learned scores.

\paragraph{Candidate ordering.}
The candidate states depend on their serialization order.  Under causal
attention, a later candidate can attend to earlier descriptions, while an
earlier candidate cannot attend to later ones; positional encodings add
further order dependence.  Related visual decision models also show changed
decisions after option reordering~\cite{yu2026visualjev}.  We therefore use the
same canonical order, \silence--\textsc{Standby}--\respond, for every training
and evaluation input.  The model is not trained to be permutation invariant,
and evaluation uses neither permutation averaging nor an order-dependent
score correction.

\section{Controller Input and Decision Flow}
\label{sec:controller_input}

\paragraph{Causal input serialization.}
Each decision begins with the controller instruction and standing user
request.  The selector then receives at most 32 recent frame turns in temporal
order.  Each turn contains an absolute \texttt{MM:SS} timestamp, one frame,
and, for completed turns, the action emitted at that timestamp.  A recent
\respond turn includes the actual answer produced by the frozen answer
backend; \silence and \textsc{Standby} turns contain only their action tags.  The latest
response older than the visual window is retained separately as prior response
memory, including its timestamp and generated answer.  This preserves useful
interaction history without restoring the aged-out frames themselves.

The current frame is the final user turn and has no action attached yet.  We
append the following candidate block:
\begin{quote}
\small\ttfamily
Select the streaming action for the current frame:\\{}
[Option Silence] There is no relevant visual evidence that warrants a response
now. [/Option Silence]\\{}
[Option Standby] Relevant evidence is present, but no new response should be
made because it would repeat an ongoing or previous response.
[/Option Standby]\\{}
[Option Response] There is sufficient new visual evidence to answer the user's
request now. [/Option Response]\\{}
[Decision]
\end{quote}
The \textsc{Standby} action uses the emitted \texttt{</Standby>} history tag.
Candidate states are read at the closing option tags, and the query state is read at
\texttt{[Decision]}.  
These positions produce the three scores in Eq.~(5).

\paragraph{Decision trace.}
The following trace shows the information available at one decision, including
its ordering, timestamps, action tags, memory placement, and candidate block.
\begin{quote}
\small\ttfamily
Standing request: Tell me whenever the person begins a new cooking step.\\[2pt]
Prior response memory:\\
- At 00:18: The person places the pan on the stove.\\[2pt]
\ldots\\
01:02 [frame]\\
</Response> The person begins slicing the onion.\\
01:03 [frame]\\
</Standby>\\
01:05 [current frame]\\[2pt]
Select the streaming action for the current frame:\\{}
[Option Silence] \ldots{} [/Option Silence]\\{}
[Option Standby] \ldots{} [/Option Standby]\\{}
[Option Response] \ldots{} [/Option Response]\\{}
[Decision]
\end{quote}
If the current frame only continues the slicing event, the controller should
score \textsc{Standby} highest because the recent answer already covers it.  If a new
step begins, it should select \respond.  Only that action invokes the answer
backend; the generated answer is then written into the subsequent interaction
history.  The backend may use its own generation wrapper, but it receives the
same causal request, frames, and earlier answers.  Replacing the backend does
not change the controller weights or candidate block.  It can nevertheless
change later action scores because backend-specific answers enter subsequent
interaction history.

\section{Additional Details on RL Training}
\label{sec:rl_details}

Whole-episode RL assigns one judged reward to each complete response schedule.
The RLOO objective compares each rollout only with peer rollouts of the same
episode, then applies that trajectory-relative signal to every decision that
produced the schedule.

\paragraph{RLOO credit assignment.}
The lowercase index $e$ identifies an episode, $k$ identifies one of the
$K=4$ trajectories sampled for that episode, and $t$ identifies a decision
within a trajectory.  Equation~(9) compares trajectory $k$ with the other
rollouts of the \emph{same} episode:
\begin{NoHyper}
\begin{equation}
 A_{e,k}=r(\tau_{e,k})-
 \frac{1}{K-1}\sum_{j\ne k}r(\tau_{e,j}).
 \tag{9, repeated}
\end{equation}
\end{NoHyper}
A trajectory scoring above its three peers has positive advantage, so its
sampled actions are reinforced; a below-peer trajectory has negative
advantage, so those actions are suppressed.  The detached advantage applies
to every response and non-response decision in the trajectory.  Equal rewards
across all four rollouts produce zero reward-based advantage.

\paragraph{Policy-gradient objective.}
The subscript \textsc{PG} in $\mathcal L_{\mathrm{PG}}$ denotes
\emph{policy gradient}.  Equation~(10) is a REINFORCE loss: it sums the log
probabilities of the actions actually sampled in a trajectory, weights that
sum by the trajectory advantage, and minimizes the negative batch total.  A
source-explicit form of the implemented objective is
\begin{NoHyper}
\begin{equation}
 \mathcal L_{\mathrm{PG}}=-\frac{1}{C}
 \sum_{e=1}^{E}\sum_{k=1}^{K} w_e A_{e,k}
 \sum_{t=1}^{T_{e,k}}
 \log\pi_\theta(a_{e,k,t}\mid x_{e,k,t}),
 \tag{10, repeated}
\end{equation}
\end{NoHyper}
The two sources are BLIP-Live and ESTP-IT.  Each contributes four episodes, and
$w_e=1/4=0.25$ averages the four episode contributions within its source.
Because both sources use the same count and weight, they contribute equally to
the source-balanced objective.  The scalar $C$ controls the global loss scale;
$w_e$ controls the relative aggregation of episodes within each source.  No
gradient passes through the reward, judge, answer backend, or sampled
history.

\begin{table*}[t]
\centering
\caption{\textbf{Backend-specific gains on ProactiveVideoQA (Table~1 revisited).}
PAUC-F uses GPT-4.1 judgments.  Green and red subscripts report the change from
the backend-only row immediately above; Mean averages WEB, EGO, TV, and VAD.
The same trained selector is used with all three answer backends.}
\label{tab:supp_backend_gains}
\small
\renewcommand{\arraystretch}{1.14}
\setlength{\tabcolsep}{5pt}
\resizebox{\textwidth}{!}{%
\begin{tabular}{l|ccc|ccc|ccc|ccc|ccc}
\toprule
Model & \multicolumn{3}{c|}{\texttt{[WEB]}} & \multicolumn{3}{c|}{\texttt{[EGO]}} & \multicolumn{3}{c|}{\texttt{[TV]}} & \multicolumn{3}{c|}{\texttt{[VAD]}} & \multicolumn{3}{c}{\texttt{[Mean]}} \\
$\omega=$ & 0.0 & 0.5 & 1.0 & 0.0 & 0.5 & 1.0 & 0.0 & 0.5 & 1.0 & 0.0 & 0.5 & 1.0 & 0.0 & 0.5 & 1.0 \\
\midrule
Qwen3.5-A3B & 51.85 & 54.24 & 56.54 & 37.62 & 39.29 & 40.82 & 33.42 & 34.47 & 35.46 & 41.90 & 43.75 & 45.51 & 41.20 & 42.94 & 44.58 \\
\rowcolor{whenblue} \method + Qwen3.5-A3B & 53.63\inc{1.78} & 58.43\inc{4.19} & 62.75\inc{6.21} & 43.26\inc{5.64} & 45.22\inc{5.93} & 47.08\inc{6.26} & 36.45\inc{3.03} & 37.11\inc{2.64} & 37.72\inc{2.26} & 37.77\dec{4.13} & 39.44\dec{4.31} & 40.96\dec{4.55} & 42.78\inc{1.58} & 45.05\inc{2.11} & 47.13\inc{2.55} \\
\midrule
GPT-5.6-Sol & 57.62 & 60.35 & 62.87 & 31.01 & 32.03 & 32.92 & 38.75 & 40.94 & 42.74 & 33.59 & 34.81 & 35.90 & 40.24 & 42.03 & 43.61 \\
\rowcolor{whenblue} \method + GPT-5.6-Sol & 55.06\dec{2.56} & 59.51\dec{0.84} & 63.57\inc{0.70} & 38.03\inc{7.02} & 39.61\inc{7.58} & 41.10\inc{8.18} & 37.72\dec{1.03} & 38.48\dec{2.46} & 39.19\dec{3.55} & 36.74\inc{3.15} & 38.38\inc{3.57} & 39.85\inc{3.95} & 41.89\inc{1.65} & 44.00\inc{1.97} & 45.93\inc{2.32} \\
\midrule
Gemini-3.8-Flash & 51.22 & 53.84 & 56.15 & 19.12 & 19.44 & 19.71 & 30.56 & 31.78 & 32.76 & 0.33 & 0.33 & 0.33 & 25.31 & 26.35 & 27.24 \\
\rowcolor{whenblue} \method + Gemini-3.8-Flash & 52.94\inc{1.72} & 57.26\inc{3.42} & 61.20\inc{5.05} & 40.78\inc{21.66} & 42.61\inc{23.17} & 44.33\inc{24.62} & 38.23\inc{7.67} & 39.29\inc{7.51} & 40.26\inc{7.50} & 39.04\inc{38.71} & 41.27\inc{40.94} & 43.22\inc{42.89} & 42.75\inc{17.44} & 45.11\inc{18.76} & 47.25\inc{20.01} \\
\bottomrule
\end{tabular}%
}
\end{table*}

\begin{table*}[t]
\centering
\caption{\textbf{Comparison by response-decision model scale.}
All rows use the ProactiveVideoQA protocol from Table~1.  MMDuet2 and
VideoChat3 use one model for both response decisions and answer generation;
\method instead uses the listed 2B selector for continuous monitoring and a
separate frozen Qwen3.5-A3B answer backend only after \respond.}
\label{tab:supp_comparable_models}
\small
\renewcommand{\arraystretch}{1.14}
\setlength{\tabcolsep}{4.5pt}
\resizebox{\textwidth}{!}{%
\begin{tabular}{lc|ccc|ccc|ccc|ccc|ccc}
\toprule
Model & \begin{tabular}{@{}c@{}}Decision\\model\end{tabular} & \multicolumn{3}{c|}{\texttt{[WEB]}} & \multicolumn{3}{c|}{\texttt{[EGO]}} & \multicolumn{3}{c|}{\texttt{[TV]}} & \multicolumn{3}{c|}{\texttt{[VAD]}} & \multicolumn{3}{c}{\texttt{[Mean]}} \\
$\omega=$ & & 0.0 & 0.5 & 1.0 & 0.0 & 0.5 & 1.0 & 0.0 & 0.5 & 1.0 & 0.0 & 0.5 & 1.0 & 0.0 & 0.5 & 1.0 \\
\midrule
MMDuet2 & 3B & 50.69 & 56.51 & 61.46 & 31.64 & 32.28 & 32.89 & 30.34 & 32.29 & 33.91 & 14.70 & 14.97 & 15.22 & 31.84 & 34.01 & 35.87 \\
VideoChat3 & 4B & 33.68 & 34.70 & 35.68 & 28.86 & 29.71 & 30.51 & 36.90 & 39.53 & 41.89 & 22.84 & 23.26 & 23.66 & 30.57 & 31.80 & 32.94 \\
\rowcolor{whenblue} \method + Qwen3.5-A3B & 2B & 53.63 & 58.43 & 62.75 & 43.26 & 45.22 & 47.08 & 36.45 & 37.11 & 37.72 & 37.77 & 39.44 & 40.96 & 42.78 & 45.05 & 47.13 \\
\bottomrule
\end{tabular}%
}
\end{table*}

\begin{table}[t]
\centering
\caption{\textbf{Concise efficiency summary (Tables~4 and~5 revisited).}
Full-benchmark baseline-to-\method cost reduction; s/ex. denotes seconds per
example, and M denotes million API tokens. PAUC-F uses $\omega=0.5$.}
\label{tab:supp_efficiency_summary}
\scriptsize
\renewcommand{\arraystretch}{1.12}
\setlength{\tabcolsep}{2.5pt}
\resizebox{\columnwidth}{!}{%
\begin{tabular}{lllcr}
\toprule
Backend & Benchmark & Reduction & \begin{tabular}{@{}c@{}}PAUC-F\\base $\rightarrow$ ours\end{tabular} & Gain \\
\midrule
Qwen3.5-A3B & ProactiveVideoQA & 88.8\% (328$\rightarrow$36.6 s/ex.; $9.0\times$) & $42.94\rightarrow45.05$ & $+2.11$ \\
Qwen3.5-A3B & ESTP-Bench & 87.3\% (638$\rightarrow$80.7 s/ex.; $7.9\times$) & $26.20\rightarrow28.99$ & $+2.79$ \\
GPT-5.6-Sol & ProactiveVideoQA & 95.3\% (205.4M$\rightarrow$9.7M tokens) & $42.03\rightarrow44.00$ & $+1.97$ \\
Gemini-3.8-Flash & ProactiveVideoQA & 96.6\% (1592.2M$\rightarrow$53.4M tokens) & $26.35\rightarrow45.11$ & $+18.76$ \\
\bottomrule
\end{tabular}%
}
\end{table}

\paragraph{Why RLOO rather than GRPO.}
Each collected batch receives one fresh on-policy update.  RLOO supplies a
within-episode baseline without a learned critic, old-policy replay, or group
standard-deviation normalization.  A clipped GRPO ratio equals one on that
first update, so making clipping active would require additional replay passes
and optimizer steps.  We therefore use RLOO for these costly complete
trajectories.  This choice follows our collection schedule rather than a
general claim that RLOO is superior to GRPO.

\paragraph{Batch size, rollout count, and normalization.}
The uppercase $E=8$ is the number of distinct episodes per update: four from
BLIP-Live and four from ESTP-IT.  This fixed 4:4 design implements the 50/50
training-data mixture while keeping both sources present in every update.  For
each episode, $K=4$ complete trajectories provide three independent peers for
the leave-one-out baseline while bounding answer-generation and judging cost.
We treat both values as fixed batching choices rather than tuned optima.

The update contains $EK=8\times4=32$ trajectories; this gives the first factor
of 32 in $C$.  This quantity is independent of the other 32 in the
normalizer.  For each trajectory, Eq.~(10) sums rather than averages its
decision-level log-probabilities.  We normalize this sum by a fixed reference
horizon $H=32$, giving the second factor and hence
\[
 C=(EK)H=(8\times4)\times32=32\times32=1024.
\]

The choice $H=32$ follows the established temporal scale of the selector.  Its
supervised initialization uses 32-frame causal clips, and each decision at RL
time likewise observes at most the 32 most recent frames.  The initial rollout
recipe used a corresponding 32-decision horizon, so dividing by 32 set the
working magnitude of the policy-gradient and regularization losses.  When we
moved to complete-episode RL, we retained this reference value to keep the
loss scale fixed while changing the rollout construction.  At
the 1-FPS sampling rate, 32 decisions correspond to approximately 32 seconds
of streaming interaction, although $H$ is a normalization constant rather
than a duration cutoff.

Because $H$ is fixed, $T_{e,k}$ remains the actual episode length.  A trajectory
with $T_{e,k}<32$ contributes fewer log-probability terms, while one with
$T_{e,k}>32$ contributes more.  Replacing $H$ with each trajectory's
$T_{e,k}$ would instead give short and long episodes approximately equal total
weight and reduce the weight of each decision in a long interaction.  We keep
the sum-over-decisions estimator because the terminal reward evaluates the
complete response schedule.  Thus, $H$ controls numerical scale; it does not
truncate, pad, or filter episodes, and it is not an optimality claim about
episode length.

\paragraph{Supervised-anchor coefficient.}
The anchor term replays supervised action examples to preserve the action
semantics learned during initialization.  We calibrated its coefficient once,
before the first optimizer update, and then held it fixed.  Let
$g_{\mathrm{non\text{-}anchor}}$ denote the gradient of the policy-gradient,
KL, and entropy terms in Eq.~(11), and let $g_{\mathrm{anchor}}$ denote the
gradient of the unweighted supervised-anchor cross-entropy.  We targeted a
weighted anchor-gradient norm equal to 15\% of the non-anchor gradient norm:
\[
 \begin{aligned}
 \lambda
 &=0.15\frac{\lVert g_{\mathrm{non\text{-}anchor}}\rVert_2}
                  {\lVert g_{\mathrm{anchor}}\rVert_2}\\
 &=0.15\frac{0.3766456372}{16.0772696816}
 =0.0035140821.
 \end{aligned}
\]
The small coefficient reflects the larger raw cross-entropy gradient.  After
weighting, the anchor gradient has the targeted 15\% norm ratio; the value
$0.0035140821$ therefore should not be interpreted as the anchor's percentage
contribution to an update.  We kept $\lambda$ fixed for all remaining updates
without tuning it on evaluation performance.

\section{Evaluation Details and Efficiency Mechanism}
\label{sec:supp_evaluation}

\paragraph{Where the quality gains arise.}
Table~\ref{tab:supp_backend_gains} reorganizes the relevant rows of main-paper
Table~1 into three matched pairs.  In each pair, the backend-only system and
the \method-integrated system use the same answer backend; the difference is
that \method assigns response timing to the learned selector and invokes that
backend only after \respond.  These matched pairs keep the backend weights
fixed and measure the overall effect of adding the learned response controller.
That effect includes both the changed call schedule and the later histories
induced by generated answers; it is not additional answer-backend tuning.

The controller improves mean PAUC-F at every $\omega$ for all three backends,
although gains are not uniform across subsets.  Qwen decreases on VAD, while
GPT-5.6-Sol decreases on WEB at $\omega\leq0.5$ and on TV.  The controller was
trained with the Qwen answer backend and transferred unchanged to GPT-5.6-Sol
and Gemini-3.8-Flash.  It suppresses some premature or redundant calls and
preserves calls when new evidence warrants a response, while the resulting
backend answers shape later controller context.

\paragraph{Comparison by response-decision model scale.}
Table~\ref{tab:supp_comparable_models} makes the parameter-count comparison
behind the main-paper discussion explicit.  MMDuet2 initializes from a 3B
Qwen2.5-VL model~\cite{wang2026mmduet2}, and VideoChat3 reports a 4B
model~\cite{li2026videochat3}.  Both use the same generative model to decide
whether to respond and to produce the answer.  In contrast, our continuously
running response controller uses a 2B Qwen3.5 selector, while the larger
Qwen3.5-A3B is a separate answer backend invoked only after \respond.  The
comparison therefore concerns the model that repeatedly makes response
decisions.  It does not equate total system parameter counts, architectures,
or the cost of the occasional answer-generation call.

\paragraph{Why inference becomes cheaper.}
Inference cost accumulates across the many observations at which no answer is
needed.  A backend-only system nevertheless runs the answer backend at every
evaluation timestamp to determine whether to speak.  In \method, the 2B
selector performs this continuous monitoring.  A \silence or \textsc{Standby} decision
ends the step without invoking the larger answer backend; only \respond calls
that backend, after which the generated answer is stored in the interaction
history.  The saving is therefore an amortization effect: a small model runs
frequently, while an expensive answer backend runs sparsely.

Table~\ref{tab:supp_efficiency_summary} concisely repeats main-paper
Tables~4 and~5, retaining only the measured cost reduction and PAUC-F change.

Local wall-clock totals include continuous selector execution and occasional
Qwen3.5-A3B calls and use the same node as the optimized Qwen-only baseline.
API totals measure full-benchmark tokens; avoiding multimodal prompts at
non-response timestamps produces the reduction.  Thus all entries reflect the
actual response schedules rather than an extrapolation from firing counts.

\end{document}